\documentclass[11pt]{article}
\usepackage[margin=1in]{geometry}
\usepackage{amsmath,amssymb,booktabs,graphicx,hyperref,url,natbib,microtype,array}
\usepackage{flafter}   
\usepackage[font=small]{caption}   
\usepackage{tikz}
\usetikzlibrary{positioning,arrows.meta,fit,calc,backgrounds}
\usepackage{fontawesome5}
\graphicspath{{figs/}}


\newcommand{\ns}{NodeSnap}
\newcommand{\nsl}{NodeSnap-Lite}
\def\msW{912}
\def\mpX{309.5}\def\mpY{56.5}
\def\mbTgtX{357.0}\def\mbTgtY{43.6}\def\mbTgtW{75.0}\def\mbTgtH{20.0}
\def\mcX{345.74}\def\mcY{19.38}\def\mcW{27.826}\def\mcH{27.692}\def\mcNx{4}\def\mcNy{2}
\def\mNcand{120}
\def\mTask{What are the top posts of all time on reddit?}
\def\mPrev{[button] Top -{}> CLICK}
\def\mTgtText{button menuitem TimeSort-{}-{}SortPicker Today}
\def\mTgtTag{button}\def\mTgtName{Today}
\def\mTopK{10}\def\mTopProbs{0.4880,0.1348,0.0929,0.0794,0.0311,0.0218,0.0188,0.0186,0.0128,0.0109}\def\mTgtRank{1}
\def\mProbT{0.49}\def\mProbNext{0.13}

\title{NodeSnap: Pointing Priors and Element Tokens\\ for Small Web Agents}
\author{Enrico Testi\qquad Elia Favarelli\qquad Dania De Crescenzo\\[4pt]
  \normalsize FixIA s.r.l., FixIA Open Research\\[1pt]
  \normalsize\texttt{\{enrico.testi,\,elia.favarelli,\,dania.decrescenzo\}@fixia.it}}
\date{}

\begin{document}
\maketitle

\begin{abstract}
Deploying autonomous web agents on consumer hardware requires compact vision-language models (VLMs). To help these
agents choose which page element to act on, current frameworks present candidates from the Document Object Model (DOM)
either as numbered marks on a screenshot (set-of-mark prompting) or as a textual list. While effective for frontier or
fine-tuned models, these formats fail on off-the-shelf compact VLMs, reaching only about 10\% element accuracy on
Multimodal-Mind2Web Cross-Domain. The core difficulty lies in the nesting of web elements: when using numbers, models
erroneously select an enclosing container about twice as often as the target itself.

Our key observation is that pure spatial pointing bypasses this ambiguity: resolving a pointed location to the smallest
candidate containing it lets the same models reach about 30\% accuracy without candidate lists. However, pointing by
compact models often lacks precision, making DOM semantics essential for disambiguation. To bridge this gap, we propose
NodeSnap: after the VLM predicts an initial coordinate, a small module encodes every DOM candidate into a single element
token, which the frozen VLM then scores. Each token fuses visual features, text, and geometry with a spatial pointing
prior (the candidate's position relative to the pointed location). Only this encoding module and a linear scoring layer
are trained, comprising 6.5 million parameters. NodeSnap improves element accuracy over pure pointing by 14.2, 6.8, and
8.0 percentage points on the dataset's three test splits with a GUI-specialized VLM, and also increases accuracy on the
two larger splits with a generalist model. These results suggest a more robust paradigm for small web agents: point
first, then leverage DOM and visual features to refine the selection. Code, trained models, and predictions are released.
\end{abstract}

\section{Introduction}\label{sec:intro}
Deploying autonomous web agents on consumer hardware requires small vision-language models (VLMs)
\citep{wang2025opencua,qin2025uitars}. Deployable on a single consumer GPU, these models typically function within a
budget of approximately three billion parameters; we refer to an agent built on such a backbone as a \emph{small web
agent}. Unlike arbitrary graphical user interfaces, web environments offer a rich structural substrate: the Document
Object Model (DOM) exposes the hierarchy of page elements alongside their rendered text, attributes, and bounding
boxes. To leverage this structured context, established agent architectures do not require the model to perform
unconstrained visual grounding across the entire viewport. Instead, they extract an inventory of DOM elements as
\emph{candidates} and task the model with selecting the intended target. The strategy used to present these candidates
to a small model is thus a foundational design choice for small web agents.

\begin{figure}[t]\centering
\input{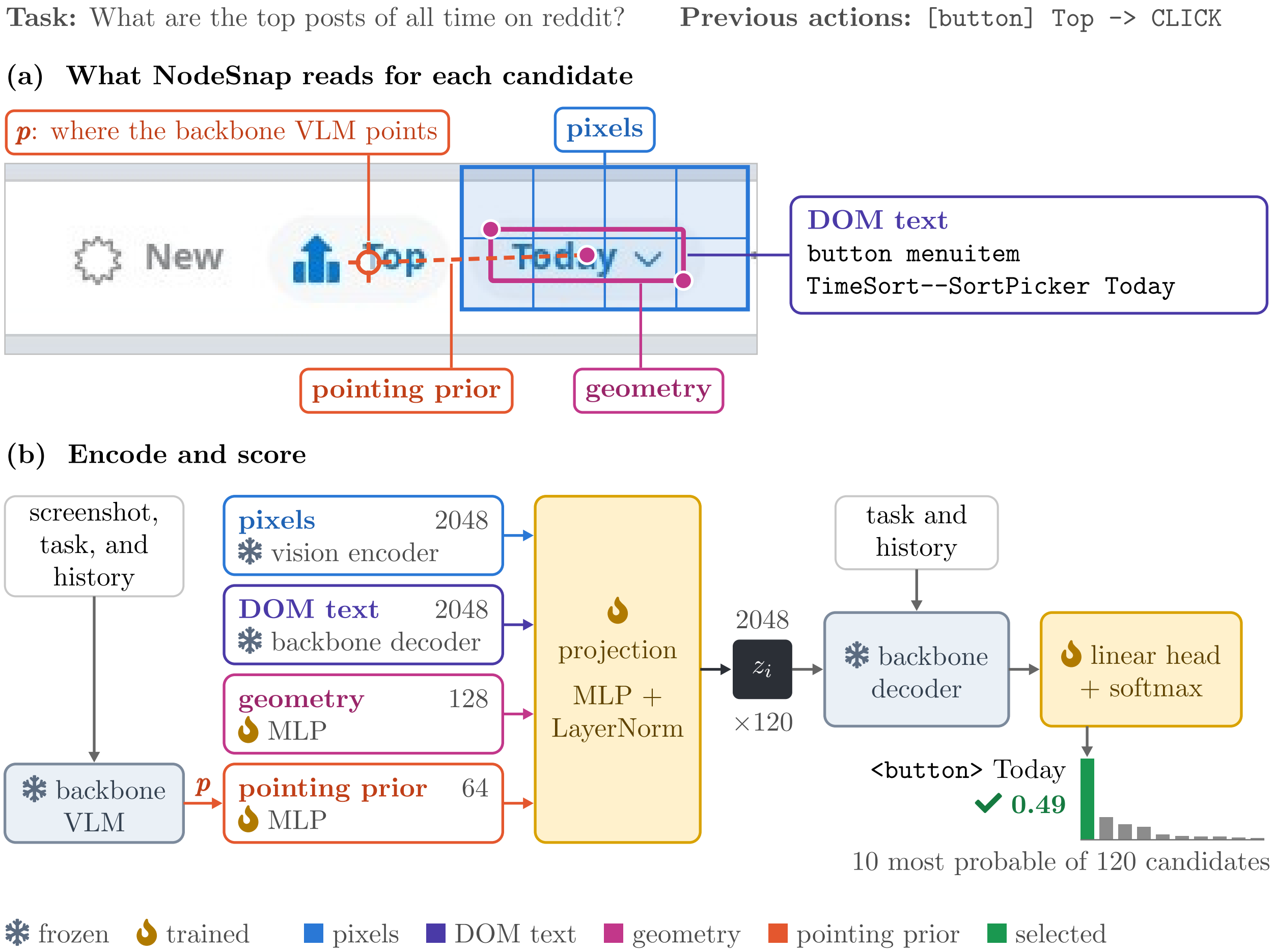}
\caption{\ns{} on a Cross-Domain screen, with Holo1.5-3B as the backbone VLM. (a)~The four descriptors of a
candidate~$i$, drawn for the target \texttt{<\mTgtTag>} ``\mTgtName'': the pixels in the $28{\times}28$-pixel cells that
its box overlaps, its DOM text, its box geometry, and the spatial pointing prior, the candidate's position relative to
the pointed location~$p$. (b)~From the screenshot, the task, and the history of previous actions, the frozen backbone
VLM points at~$p$, the center of the box it predicts. The backbone VLM's frozen vision encoder turns the pixels into
features averaged over the cells, and its frozen decoder, the backbone decoder, encodes the DOM text. Two trained MLPs
encode the geometry and the pointing prior, and a trained projection, an MLP with a LayerNorm, fuses the four vectors
into the element token~$z_i$. Each vector is labeled with its size. The backbone decoder reads the task, the history,
and the \mNcand{} element tokens in one forward pass, and a trained linear head with a softmax gives one probability
per candidate. Although $p$ falls outside the target's box, \ns{} selects the target on all three training seeds, with
mean probability \mProbT{} against \mProbNext{} for the next most probable candidate.}\label{fig:arch}
\end{figure}

Two presentation formats dominate current practice. Set-of-mark prompting \citep{yang2023som} draws the box of
every candidate on the screenshot, labels each box with a number, and asks the model for the index of the element to act
on. This technique serves as the observation interface in WebVoyager \citep{he2024webvoyager} and is evaluated in SeeAct
\citep{zheng2024seeact}. Alternatively, the textual list provides candidates as numbered lines of
DOM strings without visual marks, adopting the multiple-choice paradigm of Mind2Web \citep{deng2023mind2web}. Both
formats were conceived for frontier or fine-tuned models: set-of-mark for GPT-4V \citep{openai2023gpt4}, and textual
lists for specialized rankers tuned on heavily filtered candidate sets. Neither format was designed for small
off-the-shelf VLMs receiving dozens of unranked candidates across a full viewport. While \citet{gou2025uground} observe
that even GPT-4 planners benefit when grounding is delegated to specialized pointing, the behaviour of small open
models under these presentation formats has remained largely unexamined against the simplest baseline: direct,
candidate-free pointing on the screenshot.

We evaluate this comparison on the Multimodal-Mind2Web dataset \citep{zheng2024seeact} across two representative
off-the-shelf 3B backbones: Holo1.5-3B \citep{andreux2025holo1}, specialized for graphical user interfaces (GUIs), and
the generalist Qwen2.5-VL-3B-Instruct \citep{bai2025qwen25vl} (henceforth Qwen2.5-VL-3B). With both models, the two
standard formats prove strikingly inaccurate compared to pointing (Section~\ref{sec:analysis}). The core difficulty
stems from the hierarchical nesting of web elements. In Figure~\ref{fig:arch}(a), for instance, the button ``Today'' is
enclosed within a wider filter bar, and both appear as candidates covering that region. When constrained to an \emph{index
answer}, models must make an unguided discrete choice among overlapping candidates, erroneously selecting an enclosing
container about twice as often as the target itself. Controlled experiments isolating the visual marks from the output
format confirm that the index formulation, rather than the marks, accounts for the majority of the performance
drop.

Our key observation is that spatial pointing naturally resolves nesting ambiguity. A predicted coordinate can be
mapped deterministically to the smallest candidate enclosing it through hit-testing, relieving the model of selecting
among hierarchical containers. When pointing lands on the target, this resolution mechanism almost always recovers the
leaf element. However, pointing by small models frequently lacks spatial precision: on most screens the predicted
coordinate drifts from the target, and coordinate generation alone cannot exploit candidate DOM text to correct itself. The
semantic and structural context of the DOM thus remains indispensable for final disambiguation.

To bridge this gap, we introduce \ns{} (Figure~\ref{fig:arch}), an architecture that refines the initial pointing
coordinate using the rich multi-modal context of the DOM. After the backbone predicts an initial spatial coordinate, a
small trained encoding module projects each candidate into a single input token of the language decoder, an \emph{element
token}. Each token unifies four distinct descriptors: visual features pooled from the backbone's vision encoder, DOM text
embeddings, box geometry, and a \emph{spatial pointing prior} that encodes Euclidean distance, containment, and
hierarchical rank relative to the pointed coordinate. The frozen decoder attends across the task and all element tokens
in a single forward pass, while a linear layer scores the candidates simultaneously. The entire trainable
footprint---comprising the projection module and scoring head---totals only 6.5\,M parameters. We designate the variant
lacking the pointing prior as \nsl.

Our contributions are the following:
\begin{itemize}
\item \textbf{Failure of candidate formats.} We show that standard candidate presentation formats (set-of-mark and
      textual lists) severely degrade off-the-shelf small VLMs. Across three test splits, both formats attain only
      8.2--11.1\% element accuracy on Cross-Domain, trailing candidate-free pointing (28.3--33.3\%) by nearly twenty
      points (Section~\ref{sec:refacc}).
\item \textbf{Decomposition of grounding errors.} We introduce a factorization of element accuracy into \emph{region
      accuracy} (spatial containment) and \emph{node precision} (correct leaf selection). We demonstrate that the
      failure of candidate formats is overwhelmingly driven by node precision (29.8--35.0\% for formats vs.\ 84.5--84.7\%
      for pointing), and show that replacing index answers with coordinates recovers 62--76\% of the loss in set-of-mark
      (Sections~\ref{sec:granularity} and~\ref{sec:marks}).
\item \textbf{The \ns{} framework.} We propose \ns, combining continuous spatial pointing priors with discrete element
      tokens. With Holo1.5-3B, \ns{} improves element accuracy over pointing by 14.2, 6.8, and 8.0 percentage points on
      Cross-Task, Cross-Website, and Cross-Domain. With Qwen2.5-VL-3B, it improves accuracy by 8.6 and 4.4 points on
      Cross-Task and Cross-Domain, achieving statistically significant gains on all three seeds
      (Section~\ref{sec:main}).
\item \textbf{Disentangling the source of gain.} Through targeted ablations and capacity-matched baselines, we prove that
      performance gains originate strictly from the spatial pointing prior (+6.8 to +9.8 points on Holo1.5-3B) rather
      than architectural capacity or pretraining ($\le 2.4$ points). While element tokens provide high node precision
      (91.4--96.0\%), the prior provides the necessary region accuracy (+7.5 to +9.8 points)
      (Sections~\ref{sec:capacity} and~\ref{sec:regionnode}).
\item \textbf{Computational cost and trade-offs.} We characterize the cost of this accuracy gain: on Cross-Domain with
      Holo1.5-3B, the selector adds 85\% to the decoder tokens of pointing and requires a second pass of the vision
      encoder, but preserves single-pass non-autoregressive candidate scoring on a frozen backbone
      (Section~\ref{sec:cost}).
\end{itemize}
Code, trained models, and per-screen predictions are released with the paper.

\section{Related Work}\label{sec:related}
\paragraph{GUI grounding models.} Specialized VLMs fine-tuned to map textual instructions to screen coordinates form
the perceptual backbone of contemporary computer-use agents, including SeeClick \citep{cheng2024seeclick}, OS-Atlas
\citep{wu2024osatlas}, UGround \citep{gou2025uground}, Aguvis \citep{xu2025aguvis}, ShowUI \citep{lin2024showui}, UI-TARS
\citep{qin2025uitars}, and the Holo family \citep{andreux2025holo1}. Most of these architectures build on Qwen2-VL
\citep{wang2024qwen2vl} or Qwen2.5-VL \citep{bai2025qwen25vl}. Focusing on modular grounding, GUI-Actor
\citep{wu2025guiactor} generates candidate regions via an attention head trained on patch features from a frozen VLM and
re-scores them with a dedicated verifier. While GUI-Actor operates purely in image space by proposing bounding boxes,
\ns{} operates on structured DOM elements and directly conditions its selection on the spatial coordinate predicted by
the backbone.

\paragraph{Candidate presentation for web agents.} In structured web navigation, MindAct \citep{deng2023mind2web} employs
a multi-choice textual formulation over candidates pre-selected by a trained ranker. Set-of-mark prompting
\citep{yang2023som}, originally conceived for GPT-4V \citep{openai2023gpt4}, serves as the visual grounding interface in
WebVoyager \citep{he2024webvoyager} and VisualWebArena \citep{koh2024visualwebarena}, while OmniParser
\citep{lu2024omniparser} extracts marks using an external UI detection model. For open models, however, associating
numeric identifiers with visual regions poses severe challenges without explicit visual-index alignment
\citep{yan2024somllava}, and the marks can degrade base accuracy \citep{wan2024crg,guan2026componentbench,gan2026mag}.
While supervised fine-tuning enables models to rank candidates effectively \citep{pahuja2025explorer,yang2025magma},
particularly from pruned candidate lists \citep{zhang2026prune4web}, unassisted reliance on candidate formats remains
fragile. On Multimodal-Mind2Web, \citet{gou2025uground} observe that a GPT-4 planner grounded by a dedicated pointing
model achieves an average element accuracy of 44.8, compared to 25.6 with set-of-mark and 42.3 with textual choices. In
contrast to prior studies focusing on proprietary or fine-tuned planners, we evaluate small off-the-shelf models faced
with the complete unranked candidate inventory of the viewport, comparing standard formats against the model's own
spatial pointing.

\paragraph{Comparison with SeeAct.} SeeAct \citep{zheng2024seeact} investigates alternative grounding strategies for
GPT-4V on Multimodal-Mind2Web, evaluating element attributes, textual choices, and numbered marks. On a subset of 30
Cross-Domain tasks, it reports an action success rate of 42.0 with textual choices and 23.7 with marks, compared to 19.0
with element attributes (the only strategy that presents no candidates), attributing mark failures primarily to label
hallucination. Our findings diverge from SeeAct in both core conclusions and experimental scope. For GPT-4V, presenting
candidates is substantially superior to acting without them; for 3B models, candidate formats underperform pointing by
over fifteen points. Furthermore, because the textual list introduces no visual marks yet suffers an equivalent
collapse, this failure cannot be attributed to the marks or label hallucination alone (Section~\ref{sec:analysis}).
Finally, SeeAct's candidate-free condition relies on heuristic text-matching, whereas our pointing baseline evaluates the
same backbone localizing elements visually on the identical screens.

\paragraph{Element granularity and relaxed matching.} In web grounding, the annotated target may occupy a different
depth of the DOM tree than the element chosen by the agent. ScribeAgent \citep{shen2024scribeagent} addresses this by
accepting children and grandchildren of the target, while \citet{roder2025pipeline} identify the selection of parent
elements as a dominant failure mode in large models. Similarly, the WebLINX metric \citep{lu2024weblinx} penalizes
predictions that deviate significantly in scale from the reference. We formally quantify this granularity gap across
both index-based formats and spatial pointing, verifying all core findings under relaxed containment rules
(Sections~\ref{sec:granularity} and~\ref{sec:main}).

\paragraph{Element and region representations.} The element tokens in \ns{} synthesize two established paradigms:
linear projections into the embedding space of a language decoder, as pioneered by LLaVA \citep{liu2023llava}, and
region-of-interest (RoI) pooling on convolutional or patch grids \citep{girshick2015fastrcnn}. Pooled region tokens are
widely used in regional vision-language models \citep{zhang2024gpt4roi,ma2024groma,jiang2024chatrex}, and structural UI
models frequently incorporate bounding box geometry \citep{bai2021uibert,li2021vut,li2023spotlight,xu2020layoutlm}. The
closest antecedent is Dual-VCR \citep{kil2024dualvcr}, which pools features from a separate frozen Pix2Struct encoder
\citep{lee2023pix2struct} inside HTML element boxes and prepends them to text tokens within MindAct's ranker. Element
tokens differ fundamentally: they extract visual descriptors directly from the backbone's own vision encoder, fuse each
candidate into a single token scored globally within the frozen decoder, and incorporate a spatial pointing prior.

\paragraph{Resolving a pointer to a target.} Resolving imprecise spatial inputs to nearby UI elements has deep
roots in human-computer interaction, from distance-weighted pointer resolution \citep{grossman2005bubble} and Bayesian touch
modeling \citep{bi2013bayesian} to layout-based resolution in Tree-of-Lens \citep{fan2024treeoflens}. The spatial pointing
prior provides \ns{} with equivalent geometric invariants---relative spatial distance, scale, and hierarchical containment
rank---enabling the selector to learn an optimal resolution policy tailored to the backbone's pointing distribution.

\section{Problem Formulation and Evaluation Protocol}\label{sec:protocol}
We formalize the web element selection task, detail the dataset curation pipeline, introduce the evaluation backbones
and baseline conditions, and establish the statistical protocol governing all empirical comparisons.

\subsection{Problem formulation}\label{sec:task}
A \emph{screen} constitutes the input to an agent's discrete decision step. It comprises a viewport screenshot of the
visible page, the natural-language task instruction, the history of previous actions, and a candidate set
$\mathcal{C}=\{c_1,\dots,c_N\}$ extracted from the DOM. Each candidate $c_i$ is associated with a bounding box $b_i$ in
screenshot pixel coordinates and a string $s_i$, its \emph{DOM text}. The DOM text serializes the candidate's HTML tag,
its role in the Accessible Rich Internet Applications (ARIA) specification, an attribute-derived label, and its rendered
text. Annotations from Mind2Web designate the valid candidates for each step, forming the target set
$\mathcal{T}\subseteq\mathcal{C}$. On 95.1--98.3\% of the test screens, this set contains a single element, the
\emph{target}; when multiple elements qualify, each is accepted as a target. A model selects at most one candidate
$\hat c$, and performance is measured by \emph{element accuracy}, defined as the proportion of screens where
$\hat c\in\mathcal{T}$; omitting a selection is penalized as an error. Differences in element accuracy are reported in
percentage points (points) and computed prior to rounding.

\subsection{Dataset and candidate extraction}\label{sec:data}
Our experiments utilize the Multimodal-Mind2Web dataset \citep{zheng2024seeact}, which extends Mind2Web
\citep{deng2023mind2web} with visual renderings of real-world human demonstrations. We retain all interaction steps
corresponding to click actions whose annotated target fits within a standardized viewport of $1280{\times}720$ pixels.
For each step, we sample a viewport crop uniformly from the set of positions containing the entire target, ensuring that
targets appear uniformly across viewport locations. The candidate set $\mathcal{C}$ contains all DOM elements whose
bounding box intersects the viewport and does not exceed its dimensions. On screens with 120 or more candidates
(25.3--29.5\% of test screens), we retain the 120 elements whose centers are nearest to the viewport center. Steps whose
target is excluded by this capacity threshold are discarded, filtering 9.4--17.1\% of steps across test splits. The
candidates are sorted in natural reading order (top-to-bottom, left-to-right), preserving spatial structure without
leaking target identity \citep{chi2024ordering}.

Crucially, the candidate inventory is not pre-filtered to interactive elements alone: Mind2Web preserves elements across
the full DOM hierarchy, such that 35.7--42.5\% of test candidates are generic structural \texttt{<div>} containers.
While Mind2Web preserves candidate attributes, it does not store rendered text; we recover rendered strings directly
from the sanitized HTML tree via element identifiers. Following this extraction, only 3.1--5.2\% of test candidates
lack both an attribute label and rendered text.

The training split comprises 5\,102 screens across 73 websites. Generalization is evaluated across the three canonical
Mind2Web test splits: Cross-Task (860 screens; novel tasks on seen websites), Cross-Website (656 screens; 10 novel
websites), and Cross-Domain (2\,879 screens; 53 novel websites from unobserved domains). The median screen presents
80--88 candidates. Simple heuristics fail on this benchmark: uniform random candidate selection yields only
1.5--1.8\% accuracy, selecting the most frequent list index reaches 2.8--2.9\%, and choosing the element closest to the
viewport center succeeds on 1.2--2.2\% of screens.

\subsection{Backbones}\label{sec:backbones}
Each backbone comprises a vision encoder that maps the screenshot to a spatial feature grid and an autoregressive language
decoder that processes visual features alongside prompt tokens. We evaluate two open-weights models: Qwen2.5-VL-3B
\citep{bai2025qwen25vl}, a generalist VLM, and Holo1.5-3B \citep{andreux2025holo1}, which adapts Qwen2.5-VL-3B to GUI
grounding.\footnote{Available on Hugging Face as \texttt{Hcompany/Holo1.5-3B} and \texttt{Qwen/Qwen2.5-VL-3B-Instruct}.}
Comparing both isolates whether empirical findings reflect general VLM behavior or GUI specialization. Backbone weights
remain completely unmodified: they are queried \emph{off the shelf} in reference conditions and kept \emph{frozen} when
training selectors. Only the parameter-expansion variants in Section~\ref{sec:capacity} introduce LoRA adapters to the
decoder. All models execute in 16-bit floating point (Appendix~\ref{app:impl}). As a validation of the inference
pipeline, Holo1.5-3B localizes 88.8\% of the 1\,272 instructions on ScreenSpot-V2 \citep{wu2024osatlas}
(Appendix~\ref{app:impl}).

\subsection{Reference conditions}\label{sec:reference}
\begin{figure}[!ht]\centering\includegraphics[width=\linewidth]{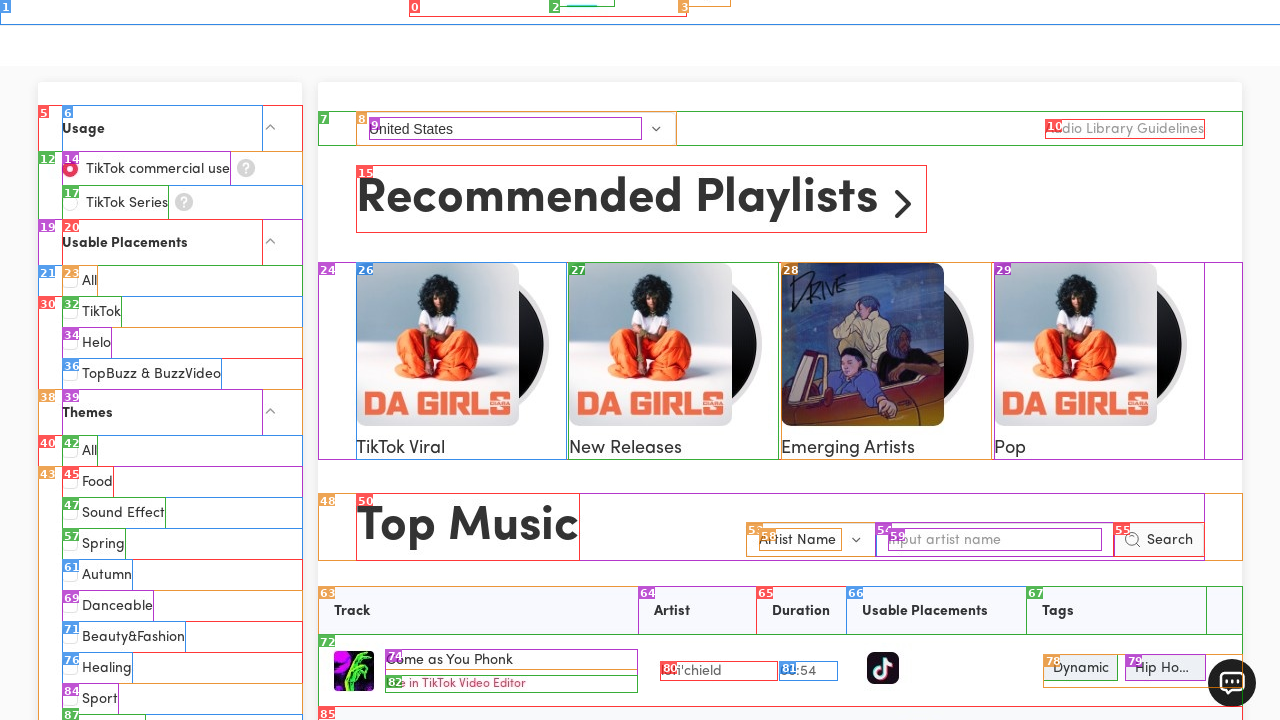}
\caption{A Cross-Website screen under set-of-mark prompting, showing 88 outlined and numbered candidates. The scene
exhibits pronounced hierarchical nesting: candidate~9 (text input) is enclosed within candidate~8 (field label), which
is further enclosed by container candidate~7. Under candidate-free pointing, the model receives the original screenshot
without visual marks.}\label{fig:example}
\end{figure}

We establish three off-the-shelf reference conditions evaluated without training on identical screens and candidate
inventories. In the two \emph{candidate formats}, the backbone receives candidate representations and emits an
\emph{index answer} (the integer label of the chosen candidate). In the third, the model receives no candidates and
outputs an unconstrained spatial location:
\begin{itemize}
\item \textbf{Set-of-mark.} The screenshot is overlaid with outlined bounding boxes and numeric labels for all
      candidates (Figure~\ref{fig:example}), prompting the model for an index answer. Labels are positioned inside the
      top-left corner of each box with semi-transparent backing to prevent mutual occlusion at high element densities
      \citep{yang2023som}.
\item \textbf{Textual list.} The model receives candidate DOM strings $s_i$ as a numbered textual sequence without
      screenshot input, prompting for an index answer.
\item \textbf{Pointing.} The model inspects the clean screenshot without marks and predicts the bounding box
      of the intended element. The centroid of this prediction defines the \emph{pointed location} $p$. The selected
      element is determined via \emph{hit-testing}: selecting the smallest candidate box enclosing $p$, mirroring how
      browser rendering engines resolve cursor clicks to DOM nodes. If the model outputs an invalid coordinate or if $p$
      falls outside all candidate boxes (1.0--3.1\% of screens), no selection is made.
\end{itemize}
All prompts format the task and recent action history using the backbone's native chat template and are decoded greedily
(Appendix~\ref{app:prompts}). For pointing---both as the standalone reference condition resolved by hit-testing and as
the first stage that supplies the pointed location $p$ to \ns{}---we query both backbones with a standardized
bounding-box prompt rather than Holo1.5-3B's native \texttt{Click(x, y)} template. Although Holo1.5-3B was fine-tuned
to emit \texttt{Click(x, y)} coordinates for single-step localization of a named UI element, our multi-step setting
presents a high-level task goal together with a structured action history; under that prompt, Holo1.5-3B omits
coordinates on 6.4--8.7\% of test screens, typically emitting a textual action continuation echoing the history format
rather than a screen location. Asking instead for a bounding box (\texttt{[x1, y1, x2, y2]}) with an explicit format
constraint leverages the grounding format of its Qwen2.5-VL-3B base model, eliminates these textual continuations
(100\% usable coordinates across all splits), and increases pointing accuracy on every split
(Appendix~\ref{app:prompts}).

\subsection{Statistical analysis}\label{sec:stats}
Because all conditions are evaluated on identical screens, pairwise comparisons employ two-sided McNemar's exact tests
\citep{mcnemar1947} computed over \emph{discordant} screens (screens where exactly one condition is correct). Reference
conditions are deterministic and evaluated once. Trained conditions are evaluated across three independent seeds; we
report mean element accuracy across seeds and evaluate significance per seed, designating a difference as significant
only when achieving $p<0.05$ across every seed. Raw $p$-values are tabulated in Appendix~\ref{app:pairs}. To account for
intra-website correlation among screens, we additionally report 95\% confidence intervals via a clustered bootstrap
resampling entire websites (10\,000 resamples; Appendix~\ref{app:pairs}).

Statistical resolution scales with sample size: between \ns{} and pointing on Holo1.5-3B, discordant screens comprise
22.5--28.0\% of each split. At this rate, tests at $\alpha=0.05$ achieve 80\% statistical power for effect sizes of at
least 5.1 points on Cross-Task, 5.2 on Cross-Website, and 2.6 on Cross-Domain. Consequently, granular ablations are
primarily conducted on Cross-Domain, while non-significant differences on smaller splits are reported as unresolved at
that split's sample size.

\section{Why Candidate Formats Fail on Small VLMs}\label{sec:analysis}
We empirically benchmark the three reference conditions, quantify the performance gap between candidate formats
and pointing, and locate the architectural breakdown in element nesting.

\subsection{Candidate formats versus pointing}\label{sec:refacc}

\paragraph{Both candidate formats are far less accurate than pointing.} Table~\ref{tab:ref} presents element accuracy
across the three reference conditions. On Cross-Domain, both candidate formats collapse, achieving only 8.2--11.1\%
across the two backbones, whereas pointing reaches 28.3--33.3\%. The same deficit persists on Cross-Task and
Cross-Website, with candidate formats falling significantly below pointing in all cases ($p<10^{-15}$). Constraining
off-the-shelf small models to select from presented candidates thus discards between two-thirds and three-quarters of
the accuracy achievable through pointing alone. This drop cannot be attributed to formatting failures: across both
backbones and candidate formats, at most 10 of the 2\,879 Cross-Domain answers fail to parse as valid candidate indices,
confirming that the errors are genuine misidentifications among candidates.

\begin{table}[!ht]\centering\small
\resizebox{\linewidth}{!}{\begin{tabular}{lcccccc}\toprule
& \multicolumn{3}{c}{Holo1.5-3B} & \multicolumn{3}{c}{Qwen2.5-VL-3B}\\
\cmidrule(lr){2-4}\cmidrule(lr){5-7}
& Cross-Task & Cross-Website & Cross-Domain & Cross-Task & Cross-Website & Cross-Domain\\\midrule
Set-of-mark & 8.6 & 7.8 & 8.6 & 9.4 & 6.4 & 8.2\\
Textual list & 9.2 & 8.1 & 9.1 & 13.4 & 10.5 & 11.1\\
Pointing & 25.7 & 24.2 & 28.3 & 30.6 & 30.2 & 33.3\\
\midrule
Uniform random candidate & 1.5 & 1.6 & 1.8 & 1.5 & 1.6 & 1.8\\
\bottomrule
\end{tabular}
}
\caption{Element accuracy (\%) of the three reference conditions on the three test splits ($n=860$, 656, and 2\,879
screens), with backbones evaluated off the shelf. Each condition is deterministic and evaluated once. Both candidate
formats fall dramatically below pointing across every split and backbone.}\label{tab:ref}\end{table}

\paragraph{Candidate selection fails even without marks.} One might expect set-of-mark to degrade performance solely
because drawing marks over the screenshot obscures visual detail. Comparing set-of-mark against the textual list rules
out this explanation: even with no screenshot and no marks, the textual list suffers a comparable collapse. On
Holo1.5-3B, the two candidate formats differ by at most 0.6 points across splits ($p\ge0.46$, not significant). On
Qwen2.5-VL-3B, the textual list improves over set-of-mark by 2.9--4.1 points ($p<0.01$), yet still trails pointing by
17.2--22.2 points across the three test splits. Because both formats degrade similarly despite taking completely
different inputs, the bottleneck points to what they share: answering with a discrete candidate index, which we examine
next.

\subsection{Factorizing grounding: region accuracy and node precision}\label{sec:granularity}

An index answer selects a single candidate, but the DOM elements of a web page are hierarchically nested. In
Figure~\ref{fig:arch}(a), the button ``Today'' lies inside a filter bar: both appear as candidates whose bounding boxes
enclose the button. We designate a candidate as a \emph{container} of a location when its bounding box encloses that
point, and a container of the target when it encloses the target's center. The target is thus one of its own containers.
On the median Cross-Domain screen, the target is enclosed by six distinct candidate containers, and it constitutes the
smallest among them on 93.3\% of screens.

\begin{figure}[!ht]\centering
\input{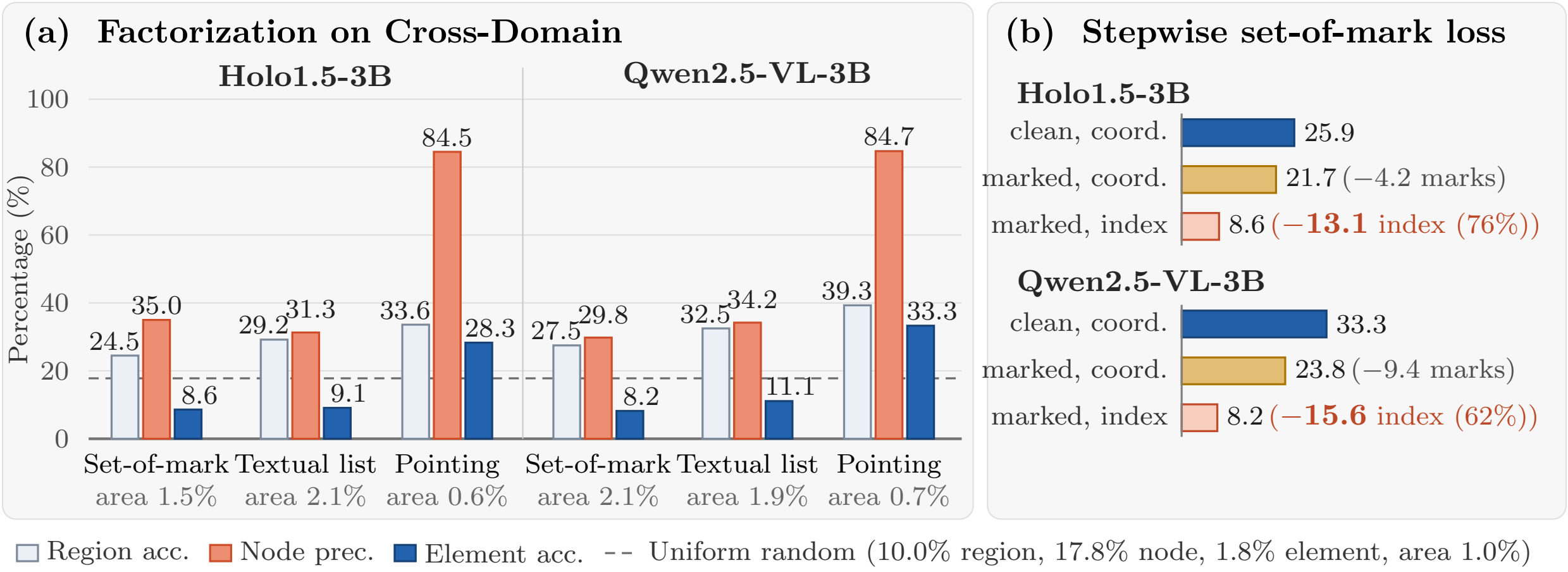}%
\caption{Diagnostic breakdown of candidate-format failures on Cross-Domain ($n=2\,879$ screens, backbones evaluated off
the shelf). (a)~Region accuracy, node precision, and element accuracy (\%), with the median selected candidate's area
relative to the viewport shown beneath each condition (the median target covers 0.6\%). Candidate formats diverge from
pointing primarily in node precision. (b)~Stepwise element accuracy (\%) when marks and discrete index answers are
introduced sequentially; coordinate answers are resolved via hit-testing using identical pointing prompts within each
backbone (bounding-box queries on Qwen2.5-VL-3B, native \texttt{Click(x, y)} queries on Holo1.5-3B), with losses
computed before rounding. Discrete index selection drives 62--76\% of the set-of-mark accuracy drop.}\label{fig:diagnosis}
\end{figure}

To disentangle coarse regional localization from the fine-grained resolution of hierarchical DOM elements, we factor
element accuracy into two orthogonal metrics. We define \emph{region accuracy} as the proportion of screens where the
selected candidate is a container enclosing the center of the target (indicating that the selection lies \emph{at the
target's location}). Conditioned on regional containment, \emph{node precision} measures the fraction of those screens
where the selected candidate is the target node itself. Region accuracy reflects whether the model identifies the
correct functional area on the page; node precision captures its ability to isolate the specific leaf element at that
location. Because every correct selection necessarily encloses the target center, element accuracy is the exact product
of the two. These metrics must be interpreted jointly: region accuracy inherently rewards expansive containers, as
trivially choosing the largest element on each screen encloses the target center on 39.5\% of Cross-Domain screens.
Figure~\ref{fig:diagnosis}(a) reports both quantities across reference conditions.

\paragraph{The candidate formats differ from pointing mainly in node precision.} Figure~\ref{fig:diagnosis}(a) reveals
that candidate formats diverge from pointing primarily in node precision. While pointing attains 84.5--84.7\% node precision,
set-of-mark and textual lists reach only 29.8--35.0\%. When models emitting index answers localize the target region
correctly, they select an enclosing container rather than the target itself in roughly two out of three instances.
Indeed, the node precision of candidate formats is closer to that of uniform random selection (17.8\%) than to
pointing. In contrast, region accuracy separates the conditions far less (24.5--32.5\% for formats vs.\ 33.6--39.3\% for
pointing), partially inflated by the expansive areas of chosen containers (median selected area of 1.5--2.1\% of the
viewport vs.\ 0.6\% for the true target).

\paragraph{Low node precision persists after excluding top-of-list positional bias.} Although index answers do show a
noticeable bias toward early positions in the candidate list---the first three candidates (at the top of the viewport)
are the target on only 0.8\% of Cross-Domain screens, yet receive 5.9--26.7\% of index answers across formats and
backbones---this positional bias accounts for only a minor share of the collapse in node precision. Excluding all selections on
these first three candidates raises node precision modestly to 33.9--41.7\%, still less than half the 84.5--84.7\%
attained by pointing. Over-selection of enclosing containers thus persists across the entire candidate list.

\paragraph{Hit-testing resolves hierarchical nesting for pointing.} Pointing circumvents candidate selection by
predicting an unconstrained continuous coordinate, delegating nesting resolution to hit-testing. Because hit-testing
deterministically selects the smallest container enclosing $p$, and because the true target is the smallest enclosing
container on 93.3\% of screens, spatial pointing reliably isolates the leaf node. An index answer provides no spatial
point. If we post-process an index prediction by selecting the smallest candidate at its center,
accuracy rises by merely 3.1--4.1 points (reaching 11.3--14.7\%), because the center of an enclosing container rarely
aligns with the target. Discrete candidate selection forces the backbone to arbitrate nesting directly, a task where
small models consistently fail.

\paragraph{Robustness under relaxed annotation matching.} Because Mind2Web human demonstrations occasionally annotate an
interactive parent or child rather than the exact functional element, we evaluate performance under relaxed containment
rules (Appendix~\ref{app:relaxed}). The \emph{contents} rule, which accepts selections lying wholly inside the target
box, yields 9.0--11.4\% for candidate formats. The \emph{full} rule, which additionally accepts any selection enclosing
the target box, raises candidate formats to 20.8--30.6\%. However, pointing reaches 32.7--38.2\% under the same relaxed
criterion, maintaining a statistically decisive advantage ($p<10^{-6}$).

\subsection{Disentangling marks from index answers}\label{sec:marks}

Set-of-mark introduces two interventions simultaneously: the marks on the screenshot and a discrete index
output format. To isolate their individual contributions, we evaluate an intermediate condition where the model inspects
marked screenshots but outputs spatial coordinates, resolved via hit-testing (Figure~\ref{fig:diagnosis}(b)). On
Qwen2.5-VL-3B, the marks reduce pointing accuracy from 33.3\% to 23.8\%, while transitioning from coordinates to index
answers inflicts a further drop to 8.2\%. The discrete index answer thus accounts for 15.6 of the 25.1 percentage points
separating set-of-mark from pointing. On Holo1.5-3B (evaluated under its native \texttt{Click(x, y)} prompt across both
coordinate conditions), the marks lower accuracy from 25.9\% to 21.7\%, while the index answer accounts for 13.1 of
the remaining 17.3 points. Across both backbones, the index formulation is responsible for 62--76\% of the total
degradation ($p<10^{-6}$ across all transitions), directly validating our diagnosis: continuous coordinates allow
deterministic leaf resolution via hit-testing, whereas discrete indexing requires models to resolve hierarchical containment
internally.

\paragraph{Implications for architectural design.} Neither existing paradigm utilizes the available representations
effectively. Index answers expose the model to the full inventory of DOM candidates but fail during hierarchical
disambiguation. Pointing resolves nesting via hit-testing but operates blind to DOM text and structural semantics.
Furthermore, pointing lacks spatial accuracy: with region accuracy limited to 33.6--39.3\%, coordinates frequently drift
outside the target entirely, where hit-testing cannot recover. Section~\ref{sec:method} introduces \ns{} to
synthesize the complementary strengths of both paradigms: the backbone points to establish coarse spatial grounding,
after which a multi-modal selector refines candidate selection by conditioning DOM representations on the pointed
location.

\section{NodeSnap: Element Tokens with a Pointing Prior}\label{sec:method}
\ns{} operates as a two-stage hybrid selector that marries continuous visual pointing with discrete structural DOM
selection. In the first stage, the frozen VLM backbone predicts an unconstrained coordinate on the clean screenshot. In
the second stage, a small trained module projects each DOM candidate into a single \emph{element token}
$z_i\in\mathbb{R}^d$ ($d=2048$), encoding visual features, text, geometry, and spatial alignment relative to the pointed
coordinate (Figure~\ref{fig:arch}). The frozen language decoder processes these tokens in a single causal forward pass,
after which a linear scoring head ranks all candidates simultaneously. \nsl{} denotes the identical architecture omitting
the pointing prior. Across both variants, the backbone remains entirely frozen; trainable parameters are restricted to the
projection MLPs, LayerNorm, and scoring head.

\subsection{Candidate descriptors}\label{sec:descriptors}
\paragraph{Pixel descriptor.} The vision encoder of Qwen2.5-VL partitions the screenshot into $14{\times}14$ patches and
merges $2{\times}2$ patch blocks into spatial features corresponding to $28{\times}28$ pixel cells. For a
$1280{\times}720$ viewport, this yields a feature grid $V$ of $46{\times}26$ cells with channel dimension $d=2048$,
matching the decoder's hidden size. For candidate $c_i$ with bounding box $b_i$, the pixel descriptor $v_i$ is computed
via region-of-interest pooling \citep{girshick2015fastrcnn} directly over $V$, taking an area-weighted average over all
intersecting cells:
\begin{equation}
v_i = \frac{\sum_{r,c}\,|b_i\cap\mathrm{cell}_{rc}|\;V_{rc}}{\sum_{r,c}\,|b_i\cap\mathrm{cell}_{rc}|}.
\end{equation}
Because pooling operates directly on the pre-extracted grid $V$, a single forward pass of the vision encoder provides
visual representations for all $N$ candidates simultaneously.

\paragraph{Text descriptor.} The DOM text $s_i$ (truncated to 48 tokens) is passed through the frozen language decoder
independently. We compute $t_i\in\mathbb{R}^d$ as the mean of the final hidden states across its tokens. Employing the
full decoder rather than raw input embeddings ensures a semantically rich contextual representation for the DOM text.
Because $s_i$ depends only on the candidate's DOM text and not on the task prompt, text descriptors can be computed in
parallel across candidates.

\paragraph{Geometry descriptor.} To capture spatial extent and position, we compute eight normalized geometric features
for bounding box $b_i$: the coordinates of its top-left corner, bottom-right corner, and center (all normalized by
viewport dimensions), alongside the natural logarithms of its normalized width and height. A two-layer MLP maps these
features to $g_i\in\mathbb{R}^{128}$.

\subsection{Spatial pointing prior}\label{sec:prior}
The backbone is first queried under the candidate-free pointing condition (Section~\ref{sec:reference}), predicting
spatial location $p$. To inject this spatial hypothesis into candidate scoring, candidate $c_i$ receives four scalar
features:
\begin{itemize}
\item normalized Euclidean distance to the pointer: $d_i = \|\mathrm{center}(b_i) - p\|_2 / \mathrm{diag}(\mathrm{viewport})$;
\item spatial containment indicator: $\delta_i = \mathbb{I}[p \in b_i]$;
\item hierarchical containment rank: $r_i = 1 - k/m$ if $p \in b_i$ (where $k \in \{0,\dots,m-1\}$ indexes the $m$
      containers enclosing $p$ sorted by ascending area, such that the smallest container receives rank 1 and the
      largest $1/m$), and $r_i = 0$ if $p \notin b_i$;
\item relative candidate scale: $a_i = \mathrm{area}(b_i) / \max_j \mathrm{area}(b_j)$.
\end{itemize}
A two-layer MLP projects $[d_i, \delta_i, r_i, a_i]$ to prior embedding $q_i\in\mathbb{R}^{64}$. Crucially, the rank
feature $r_i$ explicitly gives the selector the inductive bias of hit-testing: candidate rank 1 corresponds exactly to the
leaf element hit-testing would choose. However, because $q_i$ is integrated as a soft vector feature rather than a hard
mask, the selector remains free to override hit-testing and select an alternative element when textual or visual evidence
warrants it. When the pointing output produces an invalid coordinate, all four prior features are set to zero. On both backbones, the
pointing prior is computed from the bounding-box pointing prompt during both training and evaluation, ensuring that \ns{}
and the pointing condition use identical pointed locations.

\subsection{Projection and scoring}\label{sec:scoring}
\paragraph{Projection.} The four descriptors are concatenated into a joint representation $[v_i; t_i; g_i; q_i] \in
\mathbb{R}^{4288}$. A two-layer MLP (hidden dimension 1024, GELU activations \citep{hendrycks2016gelu}, and dropout 0.1)
followed by LayerNorm \citep{ba2016layernorm} projects this vector into the element token $z_i\in\mathbb{R}^d$. The
output of the LayerNorm is multiplied by the mean $L_2$ norm of the decoder's embedding rows divided by $\sqrt{d}$, so
that each element token has approximately the norm of an embedding row. This calibration is vital: without it,
unit-variance LayerNorm outputs would carry norm $\sqrt{d}\approx45$, severely disrupting the frozen attention layers
trained on smaller embedding norms.

\paragraph{Decision sequence.} We format the scoring query using the backbone's standard chat template. The prompt
assembles the system prompt, task description, action history, and the sequence of $N$ element tokens in reading order,
closed by the assistant generation header (Appendix~\ref{app:prompts}). We term this prompt the \emph{decision
sequence}. Because the decision sequence omits raw image tokens, the element tokens serve as the sole multimodal conduit
into the decoder. Causal attention ensures each element token attends to the task prompt and preceding candidates.

\paragraph{Scoring and training objective.} Let $h_i\in\mathbb{R}^d$ denote the decoder's final hidden state at the
position of element token $z_i$. A linear head projects this state to a scalar score $y_i = w^\top h_i + w_0$. The model
selects the candidate with the maximum score: $\hat c = \arg\max_i y_i$. Training minimizes the cross-entropy loss over
the target candidate set:
\begin{equation}
\mathcal{L} = -\log \sum_{i:\,c_i\in\mathcal{T}} \mathrm{softmax}(y)_i.
\end{equation}
The entire trainable footprint comprises the geometry and prior MLPs, the projection MLP with LayerNorm, and the linear
scoring head, totaling 6.5\,M parameters for \ns{} and 3.2\,M for \nsl.

\section{Experiments}\label{sec:experiments}
We evaluate \ns{} and \nsl{} against spatial pointing across both backbones, isolate the causal contribution of the
spatial pointing prior, analyze the resulting decomposition into region accuracy and node precision, dissect the
individual descriptors, and assess the computational trade-offs of the two-stage architecture.

\subsection{Experimental setup}\label{sec:conditions}

Table~\ref{tab:conditions} details the evaluated conditions. All trained variants are optimized on the training split,
partitioned strictly by website: 3\,744 screens from 55 \emph{fitting} websites train the parameters, while 1\,358
screens from the remaining 18 websites serve as the validation set. Model checkpoints are selected based on peak
validation accuracy across training epochs, followed by a single evaluation pass across the three test splits.

\begin{table}[!ht]\centering\small
\begin{tabular}{@{}l>{\raggedright\arraybackslash}p{0.64\linewidth}@{}}\toprule
Condition & Definition and purpose\\\midrule
\nsl{} & Element tokens computed from the pixel, text, and geometry descriptors (Section~\ref{sec:descriptors}).\\
\ns{} & \nsl{} with the pointing prior (Section~\ref{sec:prior}); the proposed method.\\
\addlinespace
\nsl{} without pixels & Without the pixel descriptor $v_i$; measures the contribution of the pixels.\\
\nsl{} without DOM text & Without the text descriptor $t_i$; measures the contribution of the DOM text.\\
Geometry only & With the geometry descriptor $g_i$ alone; measures how far the position and the size of a box
determine the answer.\\
Elements scored independently & Each candidate is scored from its descriptors and from the mean hidden state of the
decoder over the prompt, and the decoder does not read the element tokens; measures the contribution of reading the
candidates together.\\
Shuffled-text control & The text descriptors are permuted among the candidates of each screen, in training and at
test time; tests whether the DOM text contributes through its correspondence with its element.\\
Displaced-box control & The positions of the boxes are permuted among the candidates of each screen before the pixels
are pooled, and each box keeps its size; tests whether the pixels contribute through their correspondence with their
element.\\
\bottomrule\end{tabular}
\caption{Trained conditions. The backbone is frozen in all of them. The ablations and the two controls are variants
of \nsl. The variants that add capacity or pretraining are described in Section~\ref{sec:capacity}.}\label{tab:conditions}
\end{table}

\ns{} is trained for 12 epochs with a projection hidden width of 1024, whereas \nsl{}, its descriptor ablations, and
controls are trained for 6 epochs with hidden width 512 (3.2\,M parameters). As shown in Section~\ref{sec:capacity},
this architectural difference does not alter the performance of \nsl. All Holo1.5-3B conditions are evaluated across
three independent seeds. On Qwen2.5-VL-3B, \ns{} is evaluated across three seeds, while \nsl{}, descriptor ablations,
and the displaced-box control use two seeds. Appendix~\ref{app:impl} details optimization hyperparameters.

\subsection{Main results}\label{sec:main}

\paragraph{\ns{} consistently outperforms pointing across backbones.} Table~\ref{tab:result} compares the selectors
against candidate-free pointing. On Holo1.5-3B, \ns{} achieves decisive improvements over pointing: +14.2 points on
Cross-Task, +6.8 points on Cross-Website, and +8.0 points on Cross-Domain, with all three gains statistically significant
across every seed. On Qwen2.5-VL-3B, \ns{} similarly yields significant gains of +8.6 points on Cross-Task and +4.4
points on Cross-Domain. On Cross-Website (comprising only 10 websites), the observed 2.2-point difference falls below
the split's minimum resolvable effect size (5.2 points; Section~\ref{sec:stats}) and remains unresolved. The bootstrap
over websites reinforces these conclusions: the 95\% interval of the difference strictly excludes zero across the
same five test configurations, yielding a lower bound of +0.2 points even on Cross-Website with Holo1.5-3B
(Appendix~\ref{app:pairs}).

\begin{table}[!ht]\centering\small\setlength{\tabcolsep}{4.5pt}
\begin{tabular}{llr@{\hspace{6pt}}lr@{\hspace{6pt}}lr@{\hspace{6pt}}l}\toprule
& & \multicolumn{2}{c}{Cross-Task} & \multicolumn{2}{c}{Cross-Website} & \multicolumn{2}{c}{Cross-Domain}\\
\cmidrule(lr){3-4}\cmidrule(lr){5-6}\cmidrule(lr){7-8}
Backbone & Condition & acc. & $\Delta$ & acc. & $\Delta$ & acc. & $\Delta$\\\midrule
Holo1.5-3B & Pointing & 25.7 &  & 24.2 &  & 28.3 & \\
 & NodeSnap-Lite & 31.9 & $+$6.2 (3/3) & 22.6 & $-$1.6 (0/3) & 27.9 & $-$0.4 (0/3)\\
 & \textbf{NodeSnap} & \textbf{39.9} & \textbf{$+$14.2} (3/3) & \textbf{31.0} & \textbf{$+$6.8} (3/3) & \textbf{36.4} & \textbf{$+$8.0} (3/3)\\
\addlinespace
Qwen2.5-VL-3B & Pointing & 30.6 &  & 30.2 &  & 33.3 & \\
 & NodeSnap-Lite & 32.2 & $+$1.6 (0/2) & 25.2 & $-$5.0 (2/2) & 28.5 & $-$4.8 (2/2)\\
 & \textbf{NodeSnap} & \textbf{39.1} & \textbf{$+$8.6} (3/3) & \textbf{32.4} & \textbf{$+$2.2} (0/3) & \textbf{37.7} & \textbf{$+$4.4} (3/3)\\
\bottomrule
\end{tabular}

\caption{Element accuracy (\%) of pointing and of the two selectors, evaluated on identical screens. acc.: mean over
seeds. $\Delta$: difference from pointing in points (computed before rounding), followed by the count of seeds achieving
statistical significance (McNemar's exact test, $p<0.05$) out of total seeds run. \nsl{} uses the smaller baseline
configuration (Section~\ref{sec:conditions}). \ns{} (bold) is the proposed method, outperforming pointing across all six
evaluations and significantly in five.}\label{tab:result}\end{table}

\paragraph{Performance persists under relaxed annotation matching.} As with the reference conditions, we evaluate
Cross-Domain performance under relaxed matching criteria (Appendix~\ref{app:relaxed}). Under the contents rule, \ns{}
retains a statistically decisive advantage over pointing across both backbones. Under the full rule, which credits
selections enclosing the target box, pointing absorbs near-misses that land inside expansive containers, gaining
4.3--5.0 points (compared to 1.4--1.5 points for \ns). Even under this favorable reading for pointing, \ns{} maintains a
significant lead on Holo1.5-3B and achieves parity on Qwen2.5-VL-3B.

\paragraph{Element tokens alone do not surpass pointing on novel websites.} Examining \nsl{} highlights the necessity of
the pointing prior. On Holo1.5-3B, \nsl{} surpasses pointing by 6.2 points on Cross-Task, but fails to beat pointing on
Cross-Website and Cross-Domain, where differences remain below two points and lack significance. On Qwen2.5-VL-3B, whose
base pointing is 4.9--5.9 points more accurate than Holo1.5-3B, \nsl{} trails pointing by 4.8--5.0 points on both
splits ($p<0.05$ across all seeds). Without spatial conditioning, element tokens alone cannot reliably generalize to
unseen domains; the pointing prior is the indispensable mechanism unlocking out-of-domain gains.

\subsection{Isolating the pointing prior from model capacity}\label{sec:capacity}

\begin{figure}[!ht]\centering
\begin{tikzpicture}[font=\footnotesize, >={Stealth[length=1.6mm]},
  bg/.style={rounded corners=4pt, fill=black!3, draw=black!12}]
  \definecolor{cpix}{HTML}{2A78D6}\definecolor{ctxt}{HTML}{4A3AA7}\definecolor{cgeo}{HTML}{C98800}
  \definecolor{cpnt}{HTML}{E4572E}\definecolor{cok}{HTML}{1A9850}\definecolor{cbad}{HTML}{6B6B6B}
  \definecolor{cfrz}{HTML}{EAF0F6}\definecolor{cfrzb}{HTML}{7C8A9C}\definecolor{ctrn}{HTML}{FFF1CC}\definecolor{ctrnb}{HTML}{D9A200}
  \node[font=\footnotesize\bfseries, anchor=west] at (0.25, 4.15) {Configuration (Holo1.5-3B)};
  \node[font=\footnotesize\bfseries] at (6.30, 4.15) {Val.};
  \draw[black!15, thin] (0.25, 3.230) -- (16.25, 3.230);
  \draw[black!25, semithick] (0.25, 0.580) -- (16.25, 0.580);
  \node[anchor=west, font=\footnotesize, text=black!90] at (0.25, 3.550) {\nsl{}, 6 epochs, width 512};
  \node[font=\footnotesize, text=black!80] at (6.30, 3.550) {28.8};
  \node[anchor=west, font=\footnotesize, text=black!90] at (0.25, 2.910) {\nsl{}, 12 epochs, width 1024};
  \node[font=\footnotesize, text=black!80] at (6.30, 2.910) {28.8};
  \node[anchor=west, font=\footnotesize, text=black!90] at (0.25, 2.410) {\hspace{0.7em}$+$ dilated-box pixels};
  \node[font=\footnotesize, text=black!80] at (6.30, 2.410) {29.3};
  \node[anchor=west, font=\footnotesize, text=black!90] at (0.25, 1.910) {\hspace{0.7em}$+$ LoRA on the decoder};
  \node[font=\footnotesize, text=black!80] at (6.30, 1.910) {28.4};
  \node[anchor=west, font=\footnotesize, text=black!90] at (0.25, 1.410) {\hspace{0.7em}$+$ dilated-box pixels and LoRA};
  \node[font=\footnotesize, text=black!80] at (6.30, 1.410) {29.3};
  \node[anchor=west, font=\footnotesize, text=black!90] at (0.25, 0.910) {\hspace{0.7em}$+$ pretrained projection};
  \node[font=\footnotesize, text=black!80] at (6.30, 0.910) {29.7};
  \node[anchor=west, font=\footnotesize, text=black!90] at (0.25, 0.250) {\hspace{0.7em}\textbf{$+$ pointing prior (\ns{})}};
  \node[font=\footnotesize, text=cok!85!black] at (6.30, 0.250) {{\bfseries 33.8} {\scriptsize($+$5.0)}};
  \node[font=\footnotesize\bfseries, anchor=west] at (7.42, 4.15) {Cross-Task};
  \draw[black!45, semithick] (7.42, -0.000) -- (7.42, 3.800);
  \draw[black!12, thin] (7.420, -0.000) -- (7.420, 3.800);
  \node[anchor=north, font=\scriptsize, text=black!60] at (7.420, -0.030) {0};
  \draw[black!12, thin] (8.007, -0.000) -- (8.007, 3.800);
  \node[anchor=north, font=\scriptsize, text=black!60] at (8.007, -0.030) {20};
  \draw[black!12, thin] (8.593, -0.000) -- (8.593, 3.800);
  \node[anchor=north, font=\scriptsize, text=black!60] at (8.593, -0.030) {40};
  \draw[cbad, densely dashed, semithick] (8.303, -0.000) -- (8.303, 3.800);
  \filldraw[fill=cfrz!70!white, draw=cfrzb!95!black, semithick] (7.420, 3.410) rectangle (8.356, 3.690);
  \node[anchor=west, font=\scriptsize, text=black!85, inner sep=1pt] at (8.406, 3.550) {31.9};
  \filldraw[fill=cfrzb!42!white, draw=cfrzb!95!black, semithick] (7.420, 2.770) rectangle (8.303, 3.050);
  \node[anchor=west, font=\scriptsize, text=black!85, inner sep=1pt] at (8.353, 2.910) {30.1};
  \filldraw[fill=cfrzb!42!white, draw=cfrzb!95!black, semithick] (7.420, 2.270) rectangle (8.338, 2.550);
  \node[anchor=west, font=\scriptsize, text=black!85, inner sep=1pt] at (8.388, 2.410) {31.3};
  \filldraw[fill=cfrzb!42!white, draw=cfrzb!95!black, semithick] (7.420, 1.770) rectangle (8.326, 2.050);
  \node[anchor=west, font=\scriptsize, text=black!85, inner sep=1pt] at (8.376, 1.910) {30.9};
  \filldraw[fill=cfrzb!42!white, draw=cfrzb!95!black, semithick] (7.420, 1.270) rectangle (8.291, 1.550);
  \node[anchor=west, font=\scriptsize, text=black!85, inner sep=1pt] at (8.341, 1.410) {29.7};
  \filldraw[fill=cfrzb!42!white, draw=cfrzb!95!black, semithick] (7.420, 0.770) rectangle (8.373, 1.050);
  \node[anchor=west, font=\scriptsize, text=black!85, inner sep=1pt] at (8.423, 0.910) {32.5};
  \filldraw[fill=cok!82!white, draw=cok!85!black, semithick] (7.420, 0.110) rectangle (8.590, 0.390);
  \node[anchor=west, font=\footnotesize\bfseries, text=cok!80!black, inner sep=1pt] at (8.640, 0.250) {39.9 {\normalfont\scriptsize($+$9.8)}};
  \node[font=\footnotesize\bfseries, anchor=west] at (10.50, 4.15) {Cross-Website};
  \draw[black!45, semithick] (10.50, -0.000) -- (10.50, 3.800);
  \draw[black!12, thin] (10.500, -0.000) -- (10.500, 3.800);
  \node[anchor=north, font=\scriptsize, text=black!60] at (10.500, -0.030) {0};
  \draw[black!12, thin] (11.087, -0.000) -- (11.087, 3.800);
  \node[anchor=north, font=\scriptsize, text=black!60] at (11.087, -0.030) {20};
  \draw[black!12, thin] (11.673, -0.000) -- (11.673, 3.800);
  \node[anchor=north, font=\scriptsize, text=black!60] at (11.673, -0.030) {40};
  \draw[cbad, densely dashed, semithick] (11.213, -0.000) -- (11.213, 3.800);
  \filldraw[fill=cfrz!70!white, draw=cfrzb!95!black, semithick] (10.500, 3.410) rectangle (11.163, 3.690);
  \node[anchor=west, font=\scriptsize, text=black!85, inner sep=1pt] at (11.213, 3.550) {22.6};
  \filldraw[fill=cfrzb!42!white, draw=cfrzb!95!black, semithick] (10.500, 2.770) rectangle (11.213, 3.050);
  \node[anchor=west, font=\scriptsize, text=black!85, inner sep=1pt] at (11.263, 2.910) {24.3};
  \filldraw[fill=cfrzb!42!white, draw=cfrzb!95!black, semithick] (10.500, 2.270) rectangle (11.204, 2.550);
  \node[anchor=west, font=\scriptsize, text=black!85, inner sep=1pt] at (11.254, 2.410) {24.0};
  \filldraw[fill=cfrzb!42!white, draw=cfrzb!95!black, semithick] (10.500, 1.770) rectangle (11.195, 2.050);
  \node[anchor=west, font=\scriptsize, text=black!85, inner sep=1pt] at (11.245, 1.910) {23.7};
  \filldraw[fill=cfrzb!42!white, draw=cfrzb!95!black, semithick] (10.500, 1.270) rectangle (11.219, 1.550);
  \node[anchor=west, font=\scriptsize, text=black!85, inner sep=1pt] at (11.269, 1.410) {24.5};
  \filldraw[fill=cfrzb!42!white, draw=cfrzb!95!black, semithick] (10.500, 0.770) rectangle (11.216, 1.050);
  \node[anchor=west, font=\scriptsize, text=black!85, inner sep=1pt] at (11.266, 0.910) {24.4};
  \filldraw[fill=cok!82!white, draw=cok!85!black, semithick] (10.500, 0.110) rectangle (11.409, 0.390);
  \node[anchor=west, font=\footnotesize\bfseries, text=cok!80!black, inner sep=1pt] at (11.459, 0.250) {31.0 {\normalfont\scriptsize($+$6.8)}};
  \node[font=\footnotesize\bfseries, anchor=west] at (13.55, 4.15) {Cross-Domain};
  \draw[black!45, semithick] (13.55, -0.000) -- (13.55, 3.800);
  \draw[black!12, thin] (13.550, -0.000) -- (13.550, 3.800);
  \node[anchor=north, font=\scriptsize, text=black!60] at (13.550, -0.030) {0};
  \draw[black!12, thin] (14.137, -0.000) -- (14.137, 3.800);
  \node[anchor=north, font=\scriptsize, text=black!60] at (14.137, -0.030) {20};
  \draw[black!12, thin] (14.723, -0.000) -- (14.723, 3.800);
  \node[anchor=north, font=\scriptsize, text=black!60] at (14.723, -0.030) {40};
  \draw[cbad, densely dashed, semithick] (14.345, -0.000) -- (14.345, 3.800);
  \filldraw[fill=cfrz!70!white, draw=cfrzb!95!black, semithick] (13.550, 3.410) rectangle (14.368, 3.690);
  \node[anchor=west, font=\scriptsize, text=black!85, inner sep=1pt] at (14.418, 3.550) {27.9};
  \filldraw[fill=cfrzb!42!white, draw=cfrzb!95!black, semithick] (13.550, 2.770) rectangle (14.345, 3.050);
  \node[anchor=west, font=\scriptsize, text=black!85, inner sep=1pt] at (14.395, 2.910) {27.1};
  \filldraw[fill=cfrzb!42!white, draw=cfrzb!95!black, semithick] (13.550, 2.270) rectangle (14.365, 2.550);
  \node[anchor=west, font=\scriptsize, text=black!85, inner sep=1pt] at (14.415, 2.410) {27.8};
  \filldraw[fill=cfrzb!42!white, draw=cfrzb!95!black, semithick] (13.550, 1.770) rectangle (14.351, 2.050);
  \node[anchor=west, font=\scriptsize, text=black!85, inner sep=1pt] at (14.401, 1.910) {27.3};
  \filldraw[fill=cfrzb!42!white, draw=cfrzb!95!black, semithick] (13.550, 1.270) rectangle (14.363, 1.550);
  \node[anchor=west, font=\scriptsize, text=black!85, inner sep=1pt] at (14.413, 1.410) {27.7};
  \filldraw[fill=cfrzb!42!white, draw=cfrzb!95!black, semithick] (13.550, 0.770) rectangle (14.371, 1.050);
  \node[anchor=west, font=\scriptsize, text=black!85, inner sep=1pt] at (14.421, 0.910) {28.0};
  \filldraw[fill=cok!82!white, draw=cok!85!black, semithick] (13.550, 0.110) rectangle (14.618, 0.390);
  \node[anchor=west, font=\footnotesize\bfseries, text=cok!80!black, inner sep=1pt] at (14.668, 0.250) {36.4 {\normalfont\scriptsize($+$9.3)}};
  \begin{scope}[on background layer]
    \draw[bg] (0.05, 4.48) rectangle (16.40, -0.420);
  \end{scope}
  \draw[cbad, densely dashed, semithick] (0.20, -0.740) -- (0.52, -0.740);
  \node[anchor=west, font=\scriptsize, text=black!75, inner sep=1pt] at (0.58, -0.740) {12-epoch \nsl{} baseline};
  \filldraw[fill=cfrzb!42!white, draw=cfrzb!95!black, semithick] (5.20, -0.825) rectangle (5.42, -0.655);
  \node[anchor=west, font=\scriptsize, text=black!75, inner sep=1pt] at (5.48, -0.740) {Capacity / LoRA / pretraining ($\le 2.4$ pt)};
  \filldraw[fill=cok!82!white, draw=cok!85!black, semithick] (11.42, -0.825) rectangle (11.64, -0.655);
  \node[anchor=west, font=\footnotesize\bfseries, text=black!82, inner sep=1pt] at (11.70, -0.740) {\ns{} ($+$6.8 to $+$9.8 pt)};
\end{tikzpicture}%
%
\caption{Element accuracy (\%) of \nsl{} on Holo1.5-3B under capacity, LoRA, pretraining, and pointing prior variants
(means over three seeds). Val.: accuracy at the optimal validation epoch on the 18 validation websites. Rows marked $+$
modify the 12-epoch, 1024-width configuration (vertical dashed line); parenthesized gains on the bottom row give the
difference of \ns{} (bold) over that configuration, computed before rounding. The pointing prior raises test accuracy by
6.8--9.8 points across splits, whereas no capacity or pretraining variant alters it by more than 2.4 points.}
\label{fig:capacity}\end{figure}
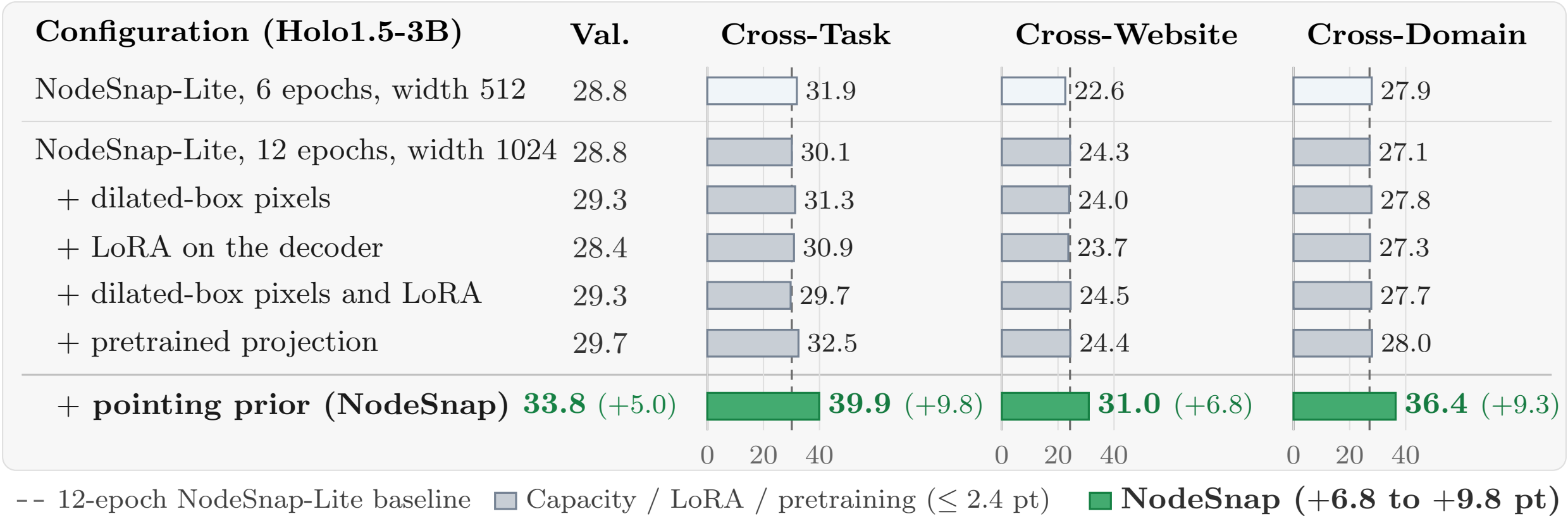

To confirm that \ns's superiority over \nsl{} stems specifically from the pointing prior rather than its 12-epoch,
1024-width training configuration, Figure~\ref{fig:capacity} presents an ablation on Holo1.5-3B matching the training
regime of \ns{} and varying individual components.

\paragraph{Capacity scaling does not improve \nsl.} Scaling \nsl{} to 12 epochs and hidden width 1024 leaves validation
accuracy unchanged at 28.8\%, shifting test split accuracy by at most 1.8 points in either direction.

\paragraph{Added parameters and pretraining fail to replicate the gain.} Introducing representational capacity or
auxiliary pretraining yields marginal effects:
\begin{itemize}
\item \textbf{dilated-box pixels}, incorporating contextual visual features pooled from an expanded box (+32 pixels);
\item \textbf{LoRA adapters} \citep{hu2022lora} of rank 16 on decoder query and value projections;
\item both dilated pixels and LoRA adapters combined;
\item a \textbf{pretrained projection}, pre-trained on 332\,020 unlabeled fitting candidates using contrastive,
      containment, and tag prediction objectives (Appendix~\ref{app:impl}).
\end{itemize}
None of these variants alters test accuracy by more than 2.4 points on any split, nor validation accuracy by more than
one point.

\paragraph{The pointing prior drives the performance leap.} In stark contrast, integrating the spatial pointing prior into
this identical configuration increases accuracy by 6.8--9.8 points across all three test splits (Figure~\ref{fig:capacity},
bottom row; $p<0.05$ across all seeds). This establishes that the advantage of \ns{} is governed by the inductive bias of
the pointing prior rather than parameter scaling, training duration, or pretraining objectives.

\subsection{Decomposition of selector performance}\label{sec:regionnode}

\begin{figure}[!ht]\centering
\input{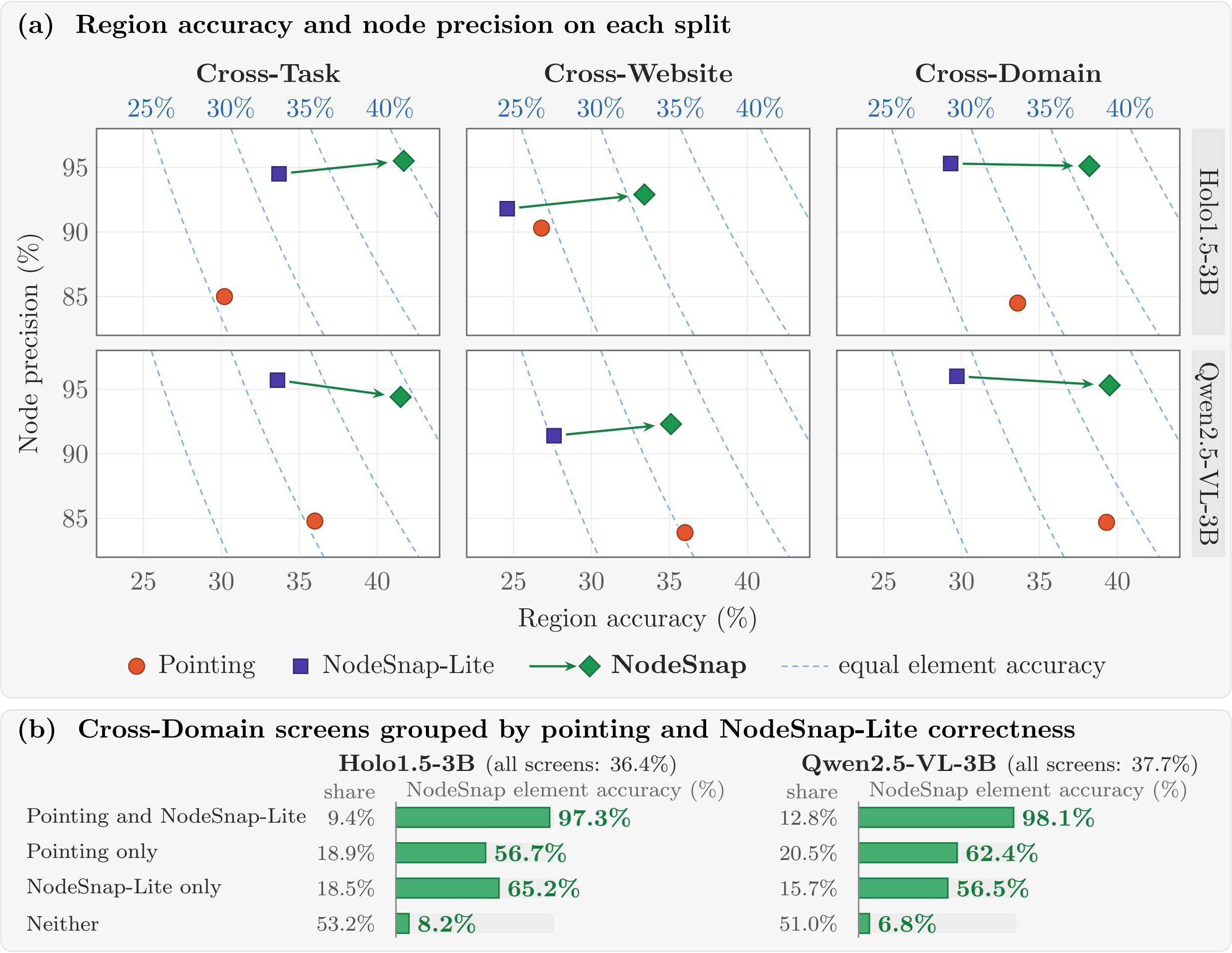}%
\caption{Selector performance decomposition across backbones (means over three seeds; two for \nsl{} on Qwen2.5-VL-3B).
\ns{} (bold) is the proposed method. (a)~Region accuracy and node precision (\%) on the three test splits ($n=860$, 656,
and 2\,879 screens), one row per backbone, with the values in Table~\ref{tab:regionnode}. Dashed curves join points of
equal element accuracy, the product of the two measures. \nsl{} elevates node precision above pointing, while \ns{}
(green arrows from \nsl) increases region accuracy by 7.5--9.8 points on every split and backbone. (b)~Cross-Domain
screens ($n=2\,879$) partitioned by correctness under pointing and \nsl{} (averaged over seed pairings): screen share and
\ns{} element accuracy (\%) within each group. \ns{} retains nearly all jointly solved screens and recovers over half of
discordantly solved screens.}\label{fig:decomposition}\end{figure}

Figure~\ref{fig:decomposition}(a) applies our diagnostic factorization to \ns{} and \nsl{}, and
Table~\ref{tab:regionnode} lists the plotted values.

\paragraph{Element tokens establish node precision; the prior injects region accuracy.} \nsl{} achieves exceptional
node precision, reaching 91.4--96.0\% across splits and backbones (compared to 83.9--90.3\% for pointing). At the
target location, multimodal element tokens arbitrate among nested candidates far more effectively than hit-testing.
However, \nsl{} suffers from deficient region accuracy, trailing pointing in five of six evaluations. Integrating the
pointing prior resolves this bottleneck, elevating region accuracy by 7.5--9.8 points across all settings while
leaving node precision essentially intact (shifting by $\le 1.3$ points). \ns{} thus unifies the strengths of both
representations: it preserves the fine-grained node precision of element tokens while matching or exceeding the regional
coverage of pointing.

\paragraph{Selectors actively override imprecise pointing.} Figure~\ref{fig:decomposition}(b) categorizes Cross-Domain
screens by whether pointing and \nsl{} succeed. While both are simultaneously correct on only 9.4--12.8\% of screens,
exactly one succeeds on 36.2--37.4\%. \ns{} preserves correctness on 97.3--98.1\% of screens where both succeed, and
captures 56.5--65.2\% of screens where only one succeeds. Strikingly, on screens where \ns{} succeeds but pointing
fails, the candidate selected by \ns{} does not contain the pointed coordinate $p$ in 91.5--95.1\% of cases. This
confirms that the pointing prior acts as continuous evidence weighed against multimodal DOM cues, rather than a rigid
constraint that binds the model to incorrect coordinates.

\subsection{Descriptor ablations and controls}\label{sec:ablations}

Table~\ref{tab:ablations} benchmarks the contribution of individual descriptors alongside targeted controls.

\begin{table}[!ht]\centering\small
\resizebox{\linewidth}{!}{\begin{tabular}{lcccccc}\toprule
& \multicolumn{3}{c}{Holo1.5-3B} & \multicolumn{3}{c}{Qwen2.5-VL-3B}\\
\cmidrule(lr){2-4}\cmidrule(lr){5-7}
& Cross-Task & Cross-Website & Cross-Domain & Cross-Task & Cross-Website & Cross-Domain\\\midrule
NodeSnap-Lite & 31.9 & 22.6 & 27.9 & 32.2 & 25.2 & 28.5\\
\addlinespace
\quad without pixels & 25.7 & 19.4 & 22.0 & 26.7 & 20.0 & 22.5\\
\quad without DOM text & 23.2 & 21.3 & 22.3 & 21.1 & 21.0 & 19.7\\
\quad geometry only & 6.2 & 4.1 & 6.8 & -- & -- & --\\
\quad elements scored independently & 28.6 & 22.6 & 24.6 & -- & -- & --\\
\quad shuffled-text control & 17.5 & 17.2 & 18.2 & -- & -- & --\\
\quad displaced-box control & 26.0 & 19.6 & 22.2 & 26.5 & 21.0 & 23.0\\
\bottomrule
\end{tabular}
}
\caption{Element accuracy (\%) of \nsl{}, descriptor ablations, and controls (means over three seeds for Holo1.5-3B, two
for Qwen2.5-VL-3B). Removing either visual or textual descriptors degrades performance, while correspondence controls
fall to or below ablation levels.}\label{tab:ablations}\end{table}

\paragraph{Visual and textual descriptors are mutually reinforcing.} On Holo1.5-3B, omitting visual pixel descriptors
reduces Cross-Domain accuracy by 5.9 points, while omitting DOM text reduces it by 5.7 points (both significant on
Cross-Task and Cross-Domain). On Qwen2.5-VL-3B, both ablations incur significant drops across all splits (5.3--6.0 points
for pixels; 4.3--11.0 points for text). Geometry descriptors alone yield only 4.1--6.8\% accuracy on Holo1.5-3B,
confirming that spatial box geometry cannot substitute for semantic and visual content.

\paragraph{Global context from decoder attention provides moderate gains.} Scoring candidates independently without
cross-candidate decoder attention reduces accuracy by 3.2 points on Cross-Task and 3.4 points on Cross-Domain ($p<0.05$).
While individual descriptors carry the bulk of predictive signal, global contextualization across element tokens
contributes roughly three percentage points on larger splits.

\paragraph{Features operate through faithful element correspondence.} To verify that descriptors convey semantic
information rather than superficial distribution statistics, our controls break feature-element alignment. Permuting
text descriptors across candidates collapses accuracy to 17.2--18.2\%, falling significantly below the text-free
ablation on Cross-Task and Cross-Domain: misaligned text acts as active distractor noise. Similarly, pooling pixel
descriptors from randomly displaced bounding boxes reduces accuracy to within one point of the pixel-free ablation
($p>0.13$, indistinguishable across all settings). Visual features contribute strictly when pooled from the candidate's
true bounding box, demonstrating that frozen VLM feature grids preserve precise spatial alignment with page layout
\citep{kuo2023fvlm}.

\subsection{Computational cost and trade-offs}\label{sec:cost}

Because \ns{} executes candidate selection subsequent to initial spatial pointing, its accuracy gains entail
computational overhead. We profile this cost on Cross-Domain with Holo1.5-3B using hardware- and precision-invariant
metrics: the number of vision encoder passes and total \emph{decoder tokens} processed per decision
(Table~\ref{tab:cost}).

\begin{table}[!ht]\centering\small
\begin{tabular}{lccc}\toprule
Condition & \begin{tabular}[b]{@{}c@{}}Passes of the\\vision encoder\end{tabular} & \begin{tabular}[b]{@{}c@{}}Decoder\\tokens\end{tabular} & \begin{tabular}[b]{@{}c@{}}Element\\accuracy (\%)\end{tabular}\\\midrule
Set-of-mark & 1 & 1\,302 & 8.6\\
Textual list & 0 & 1\,372 & 9.1\\
Pointing & 1 & 1\,326 & 28.3\\
\midrule
NodeSnap-Lite $=$ selector & 1 & 1\,132 & 27.9\\
\quad DOM texts & & 952 & \\
\quad decision sequence & & 180 & \\
\midrule
\textbf{NodeSnap} $=$ pointing $+$ selector & 2 & 2\,458 & \textbf{36.4}\\
Difference from pointing & $+$1 & $+$1\,132 ($+$85\%) & $+$8.0\\
\bottomrule
\end{tabular}

\caption{Computational profile and element accuracy on Cross-Domain with Holo1.5-3B. Vision encoder passes and decoder
tokens (input tokens processed, including vision features, excluding autoregressive generation) are reported per decision.
Differences are computed before rounding. \ns{} doubles vision passes and adds 85\% decoder tokens to bare pointing.}
\label{tab:cost}\end{table}

\paragraph{Decoder token expansion and architectural trade-offs.} A decision under \ns{} requires 1\,132 decoder tokens
for the selector stage, representing an 85\% increase over candidate-free pointing, alongside a second pass of the
vision encoder. In exchange, Cross-Domain element accuracy increases by 8.0 points. The majority of additional tokens
arise from encoding DOM texts, which are processed as short, mutually independent sequences. The decision sequence itself
contains only 180 tokens (compared to 1\,326 for pointing), as visual information enters compactly via pooled element
tokens rather than full-resolution vision token grids $V$. Furthermore, the selector requires zero autoregressive token
generation, scoring all candidates in a single forward pass, whereas pointing generates bounding-box coordinates token
by token. When evaluated without pointing, \nsl{} operates with a single vision pass and processes fewer decoder tokens
than either set-of-mark or pointing.

\paragraph{Optimization footprint.} Unlike reference conditions evaluated without training, \ns{} requires training its projection
layers on task demonstrations. However, because the 3B backbone remains frozen and spatial features can be cached,
training the 6.5\,M parameter module requires modest computational resources and converges within 12 epochs.

\section{Discussion}\label{sec:discussion}
\paragraph{Implications for agent architectures.} When exposed to small VLMs via set-of-mark or textual
lists, unranked DOM candidates degrade grounding accuracy far below the baseline achievable without candidates. This
failure is fundamentally driven by output space: discrete index selection forces small models to arbitrate among
overlapping hierarchical containers, whereas spatial pointing allows deterministic hit-testing to select the innermost
leaf. These findings indicate that small web agents should not be structured around monolithic multiple-choice prompting.
Instead, agent frameworks should adopt a sequential paradigm: predict an initial spatial coordinate to establish regional
intent, then leverage DOM text and pooled visual features to resolve fine-grained element identity.

\paragraph{Scope and generalizability.} Our empirical findings are grounded in two off-the-shelf 3B backbones, the
Multimodal-Mind2Web dataset, and single-step click actions where the target lies within the visible viewport. Full web
trajectories involve multi-page planning, scrolling, and diverse input modalities that interact with grounding accuracy.
Additionally, candidate sets in Mind2Web include structural elements across all DOM depths; candidate generators that
prune non-interactive containers or leverage Accessibility (a11y) Trees may exhibit lower nesting density, potentially
narrowing the gap between indexing and pointing. We note also that pointing accuracy in Holo1.5-3B underperformed its
generalist progenitor by 4.9--5.9 points under bounding-box queries, suggesting that domain specialization in GUI
grounding may introduce trade-offs when tasks require both visual localization and intent understanding.

\paragraph{Limitations.} Three boundaries frame our findings. First, \ns{} relies on a backbone whose vision encoder
preserves spatial layout in its feature grid, a source of candidate bounding boxes (such as a DOM, an accessibility
tree, or an element detector), and basic coordinate-pointing capability; through the pointing prior, its regional
coverage also inherits a dependence on the backbone's pointing accuracy. Second, unlike the off-the-shelf reference
conditions, \ns{} fits its selector on task demonstrations (3\,744 fitting screens); however, the 3B backbone itself
remains completely frozen throughout, with training confined to the 6.5\,M-parameter encoding module and linear scoring
layer ($\approx 0.2\%$ of the backbone's parameters). Third, our computational profile reports hardware- and
precision-invariant counts (vision encoder passes and decoder tokens) rather than wall-clock latency, as the reference
conditions and selectors ran under different 16-bit precisions in our implementation (bfloat16 vs.\ float16).

\paragraph{Future work.} Three concrete directions extend this study. First, sharing the single vision encoder pass
between initial pointing and candidate pooling would eliminate the second vision pass, while caching DOM text
descriptors across consecutive steps would avoid re-encoding UI elements that remain unchanged. Second, additional
comparative baselines would further contextualize the frozen-backbone selector: benchmarking \ns{} against a
set-of-mark backbone fine-tuned on the same fitting screens, against compute-matched multi-pass pointing (such as coarse
pointing followed by a zoomed second pass around $p$), and against a purely geometric selector trained on box geometry
and the pointing prior alone to measure the ceiling of learned hit-testing without visual or textual cues. Third,
deploying \ns{} inside an end-to-end web agent on live pages---operating over dynamic accessibility trees across
complete trajectories involving scrolling, typing, and multi-page planning---will test its execution resilience beyond
single-step clicks.

\paragraph{Reproducibility.} All experiments were conducted on a single 12\,GB NVIDIA Titan V GPU. To facilitate
replication, we release complete source code, execution scripts for all experiments, generated pointing predictions,
and analysis scripts that reproduce every figure and table at
\url{https://github.com/FixIA-Open-Research/NodeSnap}, alongside trained projection weights on Hugging Face at
\url{https://huggingface.co/FixIA/NodeSnap-Holo1.5-3B} and
\url{https://huggingface.co/FixIA/NodeSnap-Qwen2.5-VL-3B}.

\section{Conclusion}\label{sec:conclusion}
Presenting DOM candidates to small vision-language models via set-of-mark or textual lists severely degrades
element grounding accuracy. On the Cross-Domain split of Multimodal-Mind2Web, two off-the-shelf 3B backbones attain only
8.2--11.1\% accuracy with standard formats, trailing candidate-free spatial pointing (28.3--33.3\%) by nearly twenty
points. Our diagnostic analysis reveals that this failure stems from hierarchical DOM nesting: discrete index selection
drives node precision down to 29.8--35.0\% (compared to 84.5--84.7\% for pointing), as small models erroneously pick
enclosing containers over functional target leaves.

While spatial pointing circumvents nesting ambiguity through hit-testing, it frequently suffers from coarse coordinate
drift that cannot be corrected by visual coordinates alone. We present \ns, an architecture that bridges this divide by
projecting DOM candidates into multimodal element tokens enriched with a spatial pointing prior. On Holo1.5-3B, \ns{}
improves element accuracy over pointing by 14.2, 6.8, and 8.0 percentage points across Cross-Task, Cross-Website, and
Cross-Domain, and increases accuracy on the two larger splits with generalist Qwen2.5-VL-3B. Element tokens establish
superior node precision (91.4--96.0\%), while the spatial pointing prior provides essential regional coverage (+7.5 to
+9.8 points). These gains stem specifically from the pointing prior rather than capacity expansion, operating
within a small 6.5\,M parameter footprint. Taken together, these results suggest a more robust paradigm for small web
agents: point first, then leverage DOM and visual features to refine the selection.

\bibliographystyle{plainnat}
\bibliography{refs}

\begin{thebibliography}{50}
\providecommand{\natexlab}[1]{#1}
\providecommand{\url}[1]{\texttt{#1}}
\expandafter\ifx\csname urlstyle\endcsname\relax
  \providecommand{\doi}[1]{doi: #1}\else
  \providecommand{\doi}{doi: \begingroup \urlstyle{rm}\Url}\fi

\bibitem[Andreux et~al.(2025)Andreux, Skuk, Benchekroun, Bir{\'e}, Bonnet,
  Bordie, Bout, Brunel, Cedoz, Chassang, et~al.]{andreux2025holo1}
Mathieu Andreux, Breno~Baldas Skuk, Hamza Benchekroun, Emilien Bir{\'e},
  Antoine Bonnet, Riaz Bordie, Nathan Bout, Matthias Brunel, Pierre-Louis
  Cedoz, Antoine Chassang, et~al.
\newblock {Surfer-H Meets Holo1: Cost-Efficient Web Agent Powered by Open
  Weights}.
\newblock \emph{arXiv preprint arXiv:2506.02865}, 2025.

\bibitem[Ba et~al.(2016)Ba, Kiros, and Hinton]{ba2016layernorm}
Jimmy~Lei Ba, Jamie~Ryan Kiros, and Geoffrey~E. Hinton.
\newblock {Layer Normalization}.
\newblock \emph{arXiv preprint arXiv:1607.06450}, 2016.

\bibitem[Bai et~al.(2021)Bai, Zang, Xu, Sunkara, Rastogi, Chen, and
  y~Arcas]{bai2021uibert}
Chongyang Bai, Xiaoxue Zang, Ying Xu, Srinivas Sunkara, Abhinav Rastogi,
  Jindong Chen, and Blaise~Aguera y~Arcas.
\newblock {UIBert: Learning Generic Multimodal Representations for UI
  Understanding}.
\newblock In \emph{Proceedings of the Thirtieth International Joint Conference
  on Artificial Intelligence (IJCAI)}, 2021.
\newblock arXiv:2107.13731.

\bibitem[Bai et~al.(2025)Bai, Chen, Liu, Wang, Ge, Song, Dang, Wang, Wang,
  Tang, et~al.]{bai2025qwen25vl}
Shuai Bai, Keqin Chen, Xuejing Liu, Jialin Wang, Wenbin Ge, Sibo Song, Kai
  Dang, Peng Wang, Shijie Wang, Jun Tang, et~al.
\newblock {Qwen2.5-VL Technical Report}.
\newblock \emph{arXiv preprint arXiv:2502.13923}, 2025.

\bibitem[Bi and Zhai(2013)]{bi2013bayesian}
Xiaojun Bi and Shumin Zhai.
\newblock {Bayesian Touch: A Statistical Criterion of Target Selection with
  Finger Touch}.
\newblock In \emph{Proceedings of the 26th Annual ACM Symposium on User
  Interface Software and Technology (UIST)}, pages 51--60, 2013.
\newblock \doi{10.1145/2501988.2502058}.

\bibitem[Cheng et~al.(2024)Cheng, Sun, Chu, Xu, Li, Zhang, and
  Wu]{cheng2024seeclick}
Kanzhi Cheng, Qiushi Sun, Yougang Chu, Fangzhi Xu, Yantao Li, Jianbing Zhang,
  and Zhiyong Wu.
\newblock {SeeClick: Harnessing GUI Grounding for Advanced Visual GUI Agents}.
\newblock In \emph{Proceedings of the 62nd Annual Meeting of the Association
  for Computational Linguistics (ACL)}, 2024.
\newblock arXiv:2401.10935.

\bibitem[Chi et~al.(2024)Chi, Talwalkar, and Donahue]{chi2024ordering}
Wayne Chi, Ameet Talwalkar, and Chris Donahue.
\newblock {The Impact of Element Ordering on LM Agent Performance}.
\newblock \emph{arXiv preprint arXiv:2409.12089}, 2024.

\bibitem[Deng et~al.(2023)Deng, Gu, Zheng, Chen, Stevens, Wang, Sun, and
  Su]{deng2023mind2web}
Xiang Deng, Yu~Gu, Boyuan Zheng, Shijie Chen, Samuel Stevens, Boshi Wang, Huan
  Sun, and Yu~Su.
\newblock {Mind2Web: Towards a Generalist Agent for the Web}.
\newblock In \emph{Advances in Neural Information Processing Systems
  (NeurIPS)}, 2023.
\newblock arXiv:2306.06070.

\bibitem[Fan et~al.(2024)Fan, Ding, Kuo, Jiang, Zhao, Guan, Yang, Zhang, and
  Wang]{fan2024treeoflens}
Yue Fan, Lei Ding, Ching-Chen Kuo, Shan Jiang, Yang Zhao, Xinze Guan, Jie Yang,
  Yi~Zhang, and Xin~Eric Wang.
\newblock {Read Anywhere Pointed: Layout-aware GUI Screen Reading with
  Tree-of-Lens Grounding}.
\newblock In \emph{Proceedings of the 2024 Conference on Empirical Methods in
  Natural Language Processing (EMNLP)}, 2024.
\newblock arXiv:2406.19263.

\bibitem[Gan et~al.(2026)Gan, Wei, Liang, Cai, Zhang, and Ni]{gan2026mag}
Chengguang Gan, Hanjun Wei, Yunhao Liang, Zhixi Cai, Qinghao Zhang, and Shiwen
  Ni.
\newblock {MAG: A Web-Agent Benchmark and Harness for Multimodal Action and
  Guide Generation}.
\newblock \emph{arXiv preprint arXiv:2607.10079}, 2026.

\bibitem[Girshick(2015)]{girshick2015fastrcnn}
Ross Girshick.
\newblock {Fast R-CNN}.
\newblock In \emph{Proceedings of the IEEE International Conference on Computer
  Vision (ICCV)}, 2015.
\newblock arXiv:1504.08083.

\bibitem[Gou et~al.(2025)Gou, Wang, Zheng, Xie, Chang, Shu, Sun, and
  Su]{gou2025uground}
Boyu Gou, Ruohan Wang, Boyuan Zheng, Yanan Xie, Cheng Chang, Yiheng Shu, Huan
  Sun, and Yu~Su.
\newblock {Navigating the Digital World as Humans Do: Universal Visual
  Grounding for GUI Agents}.
\newblock In \emph{International Conference on Learning Representations
  (ICLR)}, 2025.
\newblock arXiv:2410.05243.

\bibitem[Grossman and Balakrishnan(2005)]{grossman2005bubble}
Tovi Grossman and Ravin Balakrishnan.
\newblock {The Bubble Cursor: Enhancing Target Acquisition by Dynamic Resizing
  of the Cursor's Activation Area}.
\newblock In \emph{Proceedings of the SIGCHI Conference on Human Factors in
  Computing Systems (CHI)}, pages 281--290, 2005.
\newblock \doi{10.1145/1054972.1055012}.

\bibitem[Guan et~al.(2026)Guan, Lin, Cheng-Yue, Wang, and
  Zhou]{guan2026componentbench}
Tianchen Guan, Xinlei Lin, Royce Cheng-Yue, Xiangjun Wang, and Shuyan Zhou.
\newblock {ComponentBench: Diagnosing Component-Level Failures in Computer-Use
  Agents}.
\newblock In \emph{Conference on Language Modeling (COLM)}, 2026.
\newblock arXiv:2608.18307.

\bibitem[He et~al.(2024)He, Yao, Ma, Yu, Dai, Zhang, Lan, and
  Yu]{he2024webvoyager}
Hongliang He, Wenlin Yao, Kaixin Ma, Wenhao Yu, Yong Dai, Hongming Zhang,
  Zhenzhong Lan, and Dong Yu.
\newblock {WebVoyager: Building an End-to-End Web Agent with Large Multimodal
  Models}.
\newblock In \emph{Proceedings of the 62nd Annual Meeting of the Association
  for Computational Linguistics (ACL)}, 2024.
\newblock arXiv:2401.13919.

\bibitem[Hendrycks and Gimpel(2016)]{hendrycks2016gelu}
Dan Hendrycks and Kevin Gimpel.
\newblock {Gaussian Error Linear Units (GELUs)}.
\newblock \emph{arXiv preprint arXiv:1606.08415}, 2016.

\bibitem[Hu et~al.(2022)Hu, Shen, Wallis, Allen-Zhu, Li, Wang, Wang, and
  Chen]{hu2022lora}
Edward~J. Hu, Yelong Shen, Phillip Wallis, Zeyuan Allen-Zhu, Yuanzhi Li, Shean
  Wang, Lu~Wang, and Weizhu Chen.
\newblock {LoRA: Low-Rank Adaptation of Large Language Models}.
\newblock In \emph{International Conference on Learning Representations
  (ICLR)}, 2022.
\newblock arXiv:2106.09685.

\bibitem[Jiang et~al.(2024)Jiang, Luo, Yang, Xiong, Chen, Zeng, Ren, and
  Zhang]{jiang2024chatrex}
Qing Jiang, Gen Luo, Yuqin Yang, Yuda Xiong, Yihao Chen, Zhaoyang Zeng, Tianhe
  Ren, and Lei Zhang.
\newblock {ChatRex: Taming Multimodal LLM for Joint Perception and
  Understanding}.
\newblock \emph{arXiv preprint arXiv:2411.18363}, 2024.

\bibitem[Kil et~al.(2024)Kil, Song, Zheng, Deng, Su, and Chao]{kil2024dualvcr}
Jihyung Kil, Chan~Hee Song, Boyuan Zheng, Xiang Deng, Yu~Su, and Wei-Lun Chao.
\newblock {Dual-View Visual Contextualization for Web Navigation}.
\newblock In \emph{Proceedings of the IEEE/CVF Conference on Computer Vision
  and Pattern Recognition (CVPR)}, 2024.
\newblock arXiv:2402.04476.

\bibitem[Koh et~al.(2024)Koh, Lo, Jang, Duvvur, Lim, Huang, Neubig, Zhou,
  Salakhutdinov, and Fried]{koh2024visualwebarena}
Jing~Yu Koh, Robert Lo, Lawrence Jang, Vikram Duvvur, Ming~Chong Lim, Po-Yu
  Huang, Graham Neubig, Shuyan Zhou, Ruslan Salakhutdinov, and Daniel Fried.
\newblock {VisualWebArena: Evaluating Multimodal Agents on Realistic Visual Web
  Tasks}.
\newblock In \emph{Proceedings of the 62nd Annual Meeting of the Association
  for Computational Linguistics (ACL)}, 2024.
\newblock arXiv:2401.13649.

\bibitem[Kuo et~al.(2023)Kuo, Cui, Gu, Piergiovanni, and Angelova]{kuo2023fvlm}
Weicheng Kuo, Yin Cui, Xiuye Gu, AJ~Piergiovanni, and Anelia Angelova.
\newblock {F-VLM: Open-Vocabulary Object Detection upon Frozen Vision and
  Language Models}.
\newblock In \emph{International Conference on Learning Representations
  (ICLR)}, 2023.
\newblock arXiv:2209.15639.

\bibitem[Lee et~al.(2023)Lee, Joshi, Turc, Hu, Liu, Eisenschlos, Khandelwal,
  Shaw, Chang, and Toutanova]{lee2023pix2struct}
Kenton Lee, Mandar Joshi, Iulia Turc, Hexiang Hu, Fangyu Liu, Julian
  Eisenschlos, Urvashi Khandelwal, Peter Shaw, Ming-Wei Chang, and Kristina
  Toutanova.
\newblock {Pix2Struct: Screenshot Parsing as Pretraining for Visual Language
  Understanding}.
\newblock In \emph{International Conference on Machine Learning (ICML)}, 2023.
\newblock arXiv:2210.03347.

\bibitem[Li and Li(2023)]{li2023spotlight}
Gang Li and Yang Li.
\newblock {Spotlight: Mobile UI Understanding using Vision-Language Models with
  a Focus}.
\newblock In \emph{International Conference on Learning Representations
  (ICLR)}, 2023.
\newblock arXiv:2209.14927.

\bibitem[Li et~al.(2021)Li, Li, Zhou, Dehghani, and Gritsenko]{li2021vut}
Yang Li, Gang Li, Xin Zhou, Mostafa Dehghani, and Alexey Gritsenko.
\newblock {VUT: Versatile UI Transformer for Multi-Modal Multi-Task User
  Interface Modeling}.
\newblock \emph{arXiv preprint arXiv:2112.05692}, 2021.

\bibitem[Lin et~al.(2025)Lin, Li, Gao, Yang, Wu, Bai, Lei, Wang, and
  Shou]{lin2024showui}
Kevin~Qinghong Lin, Linjie Li, Difei Gao, Zhengyuan Yang, Shiwei Wu, Zechen
  Bai, Weixian Lei, Lijuan Wang, and Mike~Zheng Shou.
\newblock {ShowUI: One Vision-Language-Action Model for GUI Visual Agent}.
\newblock In \emph{Proceedings of the IEEE/CVF Conference on Computer Vision
  and Pattern Recognition (CVPR)}, 2025.
\newblock arXiv:2411.17465.

\bibitem[Liu et~al.(2023)Liu, Li, Wu, and Lee]{liu2023llava}
Haotian Liu, Chunyuan Li, Qingyang Wu, and Yong~Jae Lee.
\newblock {Visual Instruction Tuning}.
\newblock In \emph{Advances in Neural Information Processing Systems
  (NeurIPS)}, 2023.
\newblock arXiv:2304.08485.

\bibitem[Loshchilov and Hutter(2019)]{loshchilov2019adamw}
Ilya Loshchilov and Frank Hutter.
\newblock {Decoupled Weight Decay Regularization}.
\newblock In \emph{International Conference on Learning Representations
  (ICLR)}, 2019.
\newblock arXiv:1711.05101.

\bibitem[L{\`u} et~al.(2024)L{\`u}, Kasner, and Reddy]{lu2024weblinx}
Xing~Han L{\`u}, Zden{\v{e}}k Kasner, and Siva Reddy.
\newblock {WebLINX: Real-World Website Navigation with Multi-Turn Dialogue}.
\newblock In \emph{International Conference on Machine Learning (ICML)}, 2024.
\newblock arXiv:2402.05930.

\bibitem[Lu et~al.(2024)Lu, Yang, Shen, and Awadallah]{lu2024omniparser}
Yadong Lu, Jianwei Yang, Yelong Shen, and Ahmed Awadallah.
\newblock {OmniParser for Pure Vision Based GUI Agent}.
\newblock \emph{arXiv preprint arXiv:2408.00203}, 2024.

\bibitem[Ma et~al.(2024)Ma, Jiang, Wu, Yuan, and Qi]{ma2024groma}
Chuofan Ma, Yi~Jiang, Jiannan Wu, Zehuan Yuan, and Xiaojuan Qi.
\newblock {Groma: Localized Visual Tokenization for Grounding Multimodal Large
  Language Models}.
\newblock In \emph{European Conference on Computer Vision (ECCV)}, 2024.
\newblock arXiv:2404.13013.

\bibitem[McNemar(1947)]{mcnemar1947}
Quinn McNemar.
\newblock {Note on the Sampling Error of the Difference Between Correlated
  Proportions or Percentages}.
\newblock \emph{Psychometrika}, 12\penalty0 (2):\penalty0 153--157, 1947.
\newblock \doi{10.1007/BF02295996}.

\bibitem[{OpenAI}(2023)]{openai2023gpt4}
{OpenAI}.
\newblock {GPT-4 Technical Report}.
\newblock \emph{arXiv preprint arXiv:2303.08774}, 2023.

\bibitem[Pahuja et~al.(2025)Pahuja, Lu, Rosset, Gou, Mitra, Whitehead, Su, and
  Awadallah]{pahuja2025explorer}
Vardaan Pahuja, Yadong Lu, Corby Rosset, Boyu Gou, Arindam Mitra, Spencer
  Whitehead, Yu~Su, and Ahmed Awadallah.
\newblock {Explorer: Scaling Exploration-driven Web Trajectory Synthesis for
  Multimodal Web Agents}.
\newblock In \emph{Findings of the Association for Computational Linguistics:
  ACL 2025}, 2025.
\newblock arXiv:2502.11357.

\bibitem[Qin et~al.(2025)Qin, Ye, Fang, Wang, Liang, Tian, Zhang, Li, Li,
  Huang, et~al.]{qin2025uitars}
Yujia Qin, Yining Ye, Junjie Fang, Haoming Wang, Shihao Liang, Shizuo Tian,
  Junda Zhang, Jiahao Li, Yunxin Li, Shijue Huang, et~al.
\newblock {UI-TARS: Pioneering Automated GUI Interaction with Native Agents}.
\newblock \emph{arXiv preprint arXiv:2501.12326}, 2025.

\bibitem[R{\"o}der et~al.(2025)R{\"o}der, Juneja, Roller, and
  Schmeier]{roder2025pipeline}
Daniel R{\"o}der, Akhil Juneja, Roland Roller, and Sven Schmeier.
\newblock {Detecting Pipeline Failures through Fine-Grained Analysis of Web
  Agents}.
\newblock \emph{arXiv preprint arXiv:2509.14382}, 2025.

\bibitem[Shen et~al.(2024)Shen, Jain, Xiao, Amlekar, Hadji, Podolny, and
  Talwalkar]{shen2024scribeagent}
Junhong Shen, Atishay Jain, Zedian Xiao, Ishan Amlekar, Mouad Hadji, Aaron
  Podolny, and Ameet Talwalkar.
\newblock {ScribeAgent: Towards Specialized Web Agents Using Production-Scale
  Workflow Data}.
\newblock \emph{arXiv preprint arXiv:2411.15004}, 2024.

\bibitem[Smith and Topin(2017)]{smith2019superconvergence}
Leslie~N. Smith and Nicholay Topin.
\newblock {Super-Convergence: Very Fast Training of Neural Networks Using Large
  Learning Rates}.
\newblock \emph{arXiv preprint arXiv:1708.07120}, 2017.

\bibitem[Wan et~al.(2024)Wan, Cho, Stengel-Eskin, and Bansal]{wan2024crg}
David Wan, Jaemin Cho, Elias Stengel-Eskin, and Mohit Bansal.
\newblock {Contrastive Region Guidance: Improving Grounding in Vision-Language
  Models without Training}.
\newblock In \emph{European Conference on Computer Vision (ECCV)}, 2024.
\newblock arXiv:2403.02325.

\bibitem[Wang et~al.(2024)Wang, Bai, Tan, Wang, Fan, Bai, Chen, Liu, Wang, Ge,
  et~al.]{wang2024qwen2vl}
Peng Wang, Shuai Bai, Sinan Tan, Shijie Wang, Zhihao Fan, Jinze Bai, Keqin
  Chen, Xuejing Liu, Jialin Wang, Wenbin Ge, et~al.
\newblock {Qwen2-VL: Enhancing Vision-Language Model's Perception of the World
  at Any Resolution}.
\newblock \emph{arXiv preprint arXiv:2409.12191}, 2024.

\bibitem[Wang et~al.(2025)Wang, Wang, Lu, Yang, Xie, Wang, Deng, Guo, Xu, Wu,
  et~al.]{wang2025opencua}
Xinyuan Wang, Bowen Wang, Dunjie Lu, Junlin Yang, Tianbao Xie, Junli Wang,
  Jiaqi Deng, Xiaole Guo, Yiheng Xu, Chen~Henry Wu, et~al.
\newblock {OpenCUA: Open Foundations for Computer-Use Agents}.
\newblock \emph{arXiv preprint arXiv:2508.09123}, 2025.

\bibitem[Wu et~al.(2025{\natexlab{a}})Wu, Cheng, Yang, Zhang, Yang, Jiang, Mu,
  Peng, Qiao, Tan, et~al.]{wu2025guiactor}
Qianhui Wu, Kanzhi Cheng, Rui Yang, Chaoyun Zhang, Jianwei Yang, Huiqiang
  Jiang, Jian Mu, Baolin Peng, Bo~Qiao, Reuben Tan, et~al.
\newblock {GUI-Actor: Coordinate-Free Visual Grounding for GUI Agents}.
\newblock \emph{arXiv preprint arXiv:2506.03143}, 2025{\natexlab{a}}.

\bibitem[Wu et~al.(2025{\natexlab{b}})Wu, Wu, Xu, Wang, Sun, Jia, Cheng, Ding,
  Chen, Liang, and Qiao]{wu2024osatlas}
Zhiyong Wu, Zhenyu Wu, Fangzhi Xu, Yian Wang, Qiushi Sun, Chengyou Jia, Kanzhi
  Cheng, Zichen Ding, Liheng Chen, Paul~Pu Liang, and Yu~Qiao.
\newblock {OS-ATLAS: Foundation Action Model for Generalist GUI Agents}.
\newblock In \emph{International Conference on Learning Representations
  (ICLR)}, 2025{\natexlab{b}}.
\newblock arXiv:2410.23218.

\bibitem[Xu et~al.(2020)Xu, Li, Cui, Huang, Wei, and Zhou]{xu2020layoutlm}
Yiheng Xu, Minghao Li, Lei Cui, Shaohan Huang, Furu Wei, and Ming Zhou.
\newblock {LayoutLM: Pre-training of Text and Layout for Document Image
  Understanding}.
\newblock In \emph{Proceedings of the 26th ACM SIGKDD Conference on Knowledge
  Discovery and Data Mining (KDD)}, 2020.
\newblock arXiv:1912.13318.

\bibitem[Xu et~al.(2025)Xu, Wang, Wang, Lu, Xie, Saha, Sahoo, Yu, and
  Xiong]{xu2025aguvis}
Yiheng Xu, Zekun Wang, Junli Wang, Dunjie Lu, Tianbao Xie, Amrita Saha, Doyen
  Sahoo, Tao Yu, and Caiming Xiong.
\newblock {Aguvis: Unified Pure Vision Agents for Autonomous GUI Interaction}.
\newblock In \emph{International Conference on Machine Learning (ICML)}, 2025.
\newblock arXiv:2412.04454.

\bibitem[Yan et~al.(2024)Yan, Yang, Wu, Zhu, Yang, Li, Lin, Wang, McAuley, Gao,
  and Wang]{yan2024somllava}
An~Yan, Zhengyuan Yang, Junda Wu, Wanrong Zhu, Jianwei Yang, Linjie Li, Kevin
  Lin, Jianfeng Wang, Julian McAuley, Jianfeng Gao, and Lijuan Wang.
\newblock {List Items One by One: A New Data Source and Learning Paradigm for
  Multimodal LLMs}.
\newblock In \emph{Conference on Language Modeling (COLM)}, 2024.
\newblock arXiv:2404.16375.

\bibitem[Yang et~al.(2023)Yang, Zhang, Li, Zou, Li, and Gao]{yang2023som}
Jianwei Yang, Hao Zhang, Feng Li, Xueyan Zou, Chunyuan Li, and Jianfeng Gao.
\newblock {Set-of-Mark Prompting Unleashes Extraordinary Visual Grounding in
  GPT-4V}.
\newblock \emph{arXiv preprint arXiv:2310.11441}, 2023.

\bibitem[Yang et~al.(2025)Yang, Tan, Wu, Zheng, Peng, Liang, Gu, Cai, Ye, Jang,
  et~al.]{yang2025magma}
Jianwei Yang, Reuben Tan, Qianhui Wu, Ruijie Zheng, Baolin Peng, Yongyuan
  Liang, Yu~Gu, Mu~Cai, Seonghyeon Ye, Joel Jang, et~al.
\newblock {Magma: A Foundation Model for Multimodal AI Agents}.
\newblock In \emph{Proceedings of the IEEE/CVF Conference on Computer Vision
  and Pattern Recognition (CVPR)}, 2025.
\newblock arXiv:2502.13130.

\bibitem[Zhang et~al.(2026)Zhang, Chen, Lu, Zhou, Yu, and
  Zhang]{zhang2026prune4web}
Jiayuan Zhang, Kaiquan Chen, Zhihao Lu, Enshen Zhou, Qian Yu, and Jing Zhang.
\newblock {Prune4Web: DOM Tree Pruning Programming for Web Agent}.
\newblock In \emph{Proceedings of the AAAI Conference on Artificial
  Intelligence}, 2026.
\newblock arXiv:2511.21398.

\bibitem[Zhang et~al.(2024)Zhang, Sun, Chen, Xiao, Shao, Zhang, Liu, Chen, and
  Luo]{zhang2024gpt4roi}
Shilong Zhang, Peize Sun, Shoufa Chen, Min Xiao, Wenqi Shao, Wenwei Zhang,
  Yu~Liu, Kai Chen, and Ping Luo.
\newblock {GPT4RoI: Instruction Tuning Large Language Model on
  Region-of-Interest}.
\newblock In \emph{European Conference on Computer Vision Workshops (ECCVW)},
  2024.
\newblock arXiv:2307.03601.

\bibitem[Zheng et~al.(2024)Zheng, Gou, Kil, Sun, and Su]{zheng2024seeact}
Boyuan Zheng, Boyu Gou, Jihyung Kil, Huan Sun, and Yu~Su.
\newblock {GPT-4V(ision) is a Generalist Web Agent, if Grounded}.
\newblock In \emph{International Conference on Machine Learning (ICML)}, 2024.
\newblock arXiv:2401.01614.

\end{thebibliography}

\appendix
\section{Implementation Details}\label{app:impl}
\paragraph{Candidates.} The label of a candidate is its first non-empty attribute among \texttt{aria-label},
\texttt{title}, \texttt{alt}, \texttt{placeholder}, \texttt{value}, \texttt{name}, and \texttt{id}. The label is
truncated to 80 characters and the rendered text to 120. The DOM text $s_i$ joins the tag, the role, the label, and the
rendered text with spaces and omits a part that repeats an earlier one. The candidates are ordered by the top edge of
their box, in bands of 8 pixels, and within a band by their left edge.

\paragraph{Training.} The trained parameters are optimised with AdamW \citep{loshchilov2019adamw}, with learning rate
$10^{-3}$ and weight decay 0.01, under a one-cycle schedule \citep{smith2019superconvergence} with 10\% warm-up. Each
step accumulates the gradients of 4 micro-batches of 2 screens, and the gradient is clipped at norm 1. The decoder runs
in float16 with loss scaling, and the trained parameters are kept in single precision. The variants with LoRA use
adapters of rank 16 with a scaling factor of 32 and dropout 0.05, trained with a learning rate of $10^{-4}$. They
accumulate 8 micro-batches of 1 screen and use gradient checkpointing. The fitting and validation websites are the same
for all conditions and seeds.

\paragraph{Pretrained projection.} The projection is trained for 3 epochs, with learning rate $3\cdot10^{-4}$, on the
332\,020 candidates of the fitting screens. Three objectives are summed, none of which uses the target. The first is
contrastive: it matches the element token computed from the pixel descriptor alone with the one computed from the text
descriptor alone, with the other candidates of the screen as negatives and a learned temperature. The second predicts
whether another candidate lies strictly inside the candidate, and the third, with weight 0.5, classifies the HTML tag
among the 32 most frequent ones. The pretrained projection then initialises training on the task.

\paragraph{Numerical precision.} The reference conditions run in bfloat16. The selectors compute the pixel and text
descriptors and process the decision sequence in float16. In float16 the vision encoder produces non-finite values on
33.1\% of the training screenshots. These screenshots are detected and recomputed with a single-precision copy of the
encoder.

\paragraph{Inference pipeline check.} We ran the ScreenSpot-V2 evaluation script released with Holo1.5 on Holo1.5-3B and
re-scored its saved generations: the model localises 88.8\% of the 1\,272 instructions. The re-scoring reads the
coordinates from the JSON action that the model emits, a format that the released script does not parse.

\section{Prompts}\label{app:prompts}
Table~\ref{tab:prompttext} gives the prompts. Every prompt follows the chat template of the backbone and is decoded
greedily, with at most 8 new tokens for an index answer and 32 for a pointing answer. The first number of an index
answer is taken as the index. A pointing answer is read as a box if it contains four numbers and as a point if it
contains two. Its coordinates are mapped from the resolution at which the backbone processes the screenshot to the
pixels of the viewport.

For pointing, Holo1.5-3B was fine-tuned to answer in the format \texttt{Click(x, y)} for single-step localization of a
named GUI element. When queried with that prompt in our multi-step setting (task goal plus structured action history),
6.4--8.7\% of its answers contain no usable coordinate: nearly all of these unparsed responses (312 of 314 across the
three test splits) are textual action continuations beginning with \texttt{Answer:} that imitate the previous-actions
format rather than returning coordinates, leaving element accuracy at 20.3--25.9\%. Asked instead for the bounding box
of the element with an explicit format constraint---matching the native grounding format of its Qwen2.5-VL-3B base
model---it outputs a usable coordinate on 100\% of screens and reaches 24.2--28.3\% (Table~\ref{tab:prompts}), remaining
more accurate even on the subset of screens where the native prompt parses. We therefore use the bounding-box prompt
uniformly on both backbones, both for the pointing condition and to compute the pointed location $p$ for
\ns's pointing prior during training and evaluation. The condition of Section~\ref{sec:marks} in which the model
answers with a coordinate on the marked screenshot was run with the default prompt of each backbone, which is the native
\texttt{Click(x, y)} prompt for Holo1.5-3B.

\begin{table}[ht]\centering\small
\begin{tabular}{@{}>{\raggedright\arraybackslash}p{0.19\linewidth}>{\raggedright\arraybackslash}p{0.77\linewidth}@{}}\toprule
Condition & Prompt\\\midrule
Set-of-mark & \emph{System:} \texttt{You are a web agent. Pick the element the next action should target.}
\emph{User:} the marked screenshot, then \texttt{Task:} $\langle$task$\rangle$ \texttt{Previous actions:}
$\langle$last five actions$\rangle$ \texttt{Every candidate element is outlined and numbered from 0 to}
$\langle N{-}1\rangle$\texttt{. Answer with the number only.}\\
\addlinespace
Textual list & \emph{System:} as for set-of-mark. \emph{User:} \texttt{Task:} $\langle$task$\rangle$
\texttt{Previous actions:} $\langle$last five actions$\rangle$ \texttt{Candidates:} one line
$\langle i\rangle$\texttt{:} $\langle s_i\rangle$ per candidate, then \texttt{Answer with the number only.}\\
\addlinespace
Pointing, bounding-box prompt & \emph{User:} the screenshot, then \texttt{Task:} $\langle$task$\rangle$
\texttt{Previous actions:} $\langle$last five actions$\rangle$ \texttt{Locate the element on the screenshot that
should be clicked next to carry out the task. Answer with its bounding box in the image, as four integers [x1, y1,
x2, y2] in pixels. Output the bounding box and nothing else.}\\
\addlinespace
Pointing, native prompt of Holo1.5-3B & As above, with the instruction \texttt{Localize an element on the GUI image
according to my instructions and output a click position as Click(x, y) with x num pixels from the left edge and y
num pixels from the top edge.}\\
\addlinespace
\ns{} and \nsl{} & \emph{System:} \texttt{You are a web agent. Each candidate element of the page is given as one
token, in reading order. Choose the element the next action should target.} \emph{User:} \texttt{Task:}
$\langle$task$\rangle$ \texttt{Previous actions:} $\langle$last five actions$\rangle$ \texttt{Candidates:} followed
by the $N$ element tokens.\\
\bottomrule\end{tabular}
\caption{Prompts of the reference conditions and of the selectors. The parts of a user message are separated by line
breaks.}\label{tab:prompttext}\end{table}

\begin{table}[ht]\centering\small
\resizebox{\linewidth}{!}{\begin{tabular}{llcccccc}\toprule
& & \multicolumn{2}{c}{Cross-Task} & \multicolumn{2}{c}{Cross-Website} & \multicolumn{2}{c}{Cross-Domain}\\
\cmidrule(lr){3-4}\cmidrule(lr){5-6}\cmidrule(lr){7-8}
Backbone & Prompt & parsed & accuracy & parsed & accuracy & parsed & accuracy\\\midrule
Holo1.5-3B & native \texttt{Click(x, y)} & 91.6 & 21.9 & 91.3 & 20.3 & 93.6 & 25.9\\
 & bounding box & 100.0 & 25.7 & 100.0 & 24.2 & 100.0 & 28.3\\
Qwen2.5-VL-3B & bounding box & 98.6 & 30.6 & 99.2 & 30.2 & 99.2 & 33.3\\
\bottomrule
\end{tabular}
}
\caption{Pointing with two prompts. Parsed: share of answers (\%) that contain a usable coordinate. Accuracy: element
accuracy (\%) after hit-testing. The bounding-box prompt is used for the pointing condition of both
backbones.}\label{tab:prompts}\end{table}

\section{Paired Tests and Accuracy per Seed}\label{app:pairs}
Tables~\ref{tab:pairs} and~\ref{tab:pairsqwen} report the paired tests behind Sections~\ref{sec:main}
to~\ref{sec:ablations}, and Table~\ref{tab:seeds} the accuracy of every seed of the two selectors.
Table~\ref{tab:cluster} gives, for the two selectors against pointing, the 95\% intervals of a bootstrap that resamples
whole websites, with 10\,000 resamples. This bootstrap allows for the correlation between the screens of a website,
which McNemar's test ignores. On Holo1.5-3B, the variants without pixels and without DOM text differ by 0.2 points on
Cross-Domain, which is not significant, although each is significantly below \nsl{}. On Qwen2.5-VL-3B, the variant
without pixels is significantly more accurate than the variant without DOM text on Cross-Task and Cross-Domain, which
indicates that this backbone relies more on the DOM text than Holo1.5-3B does.

\begin{table}[ht]\centering\footnotesize
\resizebox{\linewidth}{!}{\begin{tabular}{llccc}\toprule
Condition & Compared with & Cross-Task & Cross-Website & Cross-Domain\\\midrule
NodeSnap & pointing & \begin{tabular}[t]{@{}c@{}}3/3\\{\scriptsize ${<}10^{-4},\ {<}10^{-4},\ {<}10^{-4}$}\end{tabular} & \begin{tabular}[t]{@{}c@{}}3/3\\{\scriptsize $0.004,\ {<}10^{-4},\ {<}10^{-4}$}\end{tabular} & \begin{tabular}[t]{@{}c@{}}3/3\\{\scriptsize ${<}10^{-4},\ {<}10^{-4},\ {<}10^{-4}$}\end{tabular}\\[2pt]
NodeSnap-Lite & pointing & \begin{tabular}[t]{@{}c@{}}3/3\\{\scriptsize $0.005,\ {<}10^{-3},\ 0.02$}\end{tabular} & \begin{tabular}[t]{@{}c@{}}0/3\\{\scriptsize $0.45,\ 0.45,\ 0.64$}\end{tabular} & \begin{tabular}[t]{@{}c@{}}0/3\\{\scriptsize $0.74,\ 0.76,\ 0.33$}\end{tabular}\\[2pt]
NodeSnap & NodeSnap-Lite, same configuration & \begin{tabular}[t]{@{}c@{}}3/3\\{\scriptsize ${<}10^{-4},\ {<}10^{-4},\ {<}10^{-4}$}\end{tabular} & \begin{tabular}[t]{@{}c@{}}3/3\\{\scriptsize $0.02,\ {<}10^{-4},\ {<}10^{-4}$}\end{tabular} & \begin{tabular}[t]{@{}c@{}}3/3\\{\scriptsize ${<}10^{-4},\ {<}10^{-4},\ {<}10^{-4}$}\end{tabular}\\[2pt]
NodeSnap-Lite & without pixels & \begin{tabular}[t]{@{}c@{}}3/3\\{\scriptsize ${<}10^{-4},\ {<}10^{-4},\ {<}10^{-3}$}\end{tabular} & \begin{tabular}[t]{@{}c@{}}1/3\\{\scriptsize $0.003,\ 0.22,\ 0.10$}\end{tabular} & \begin{tabular}[t]{@{}c@{}}3/3\\{\scriptsize ${<}10^{-4},\ {<}10^{-4},\ {<}10^{-4}$}\end{tabular}\\[2pt]
NodeSnap-Lite & without DOM text & \begin{tabular}[t]{@{}c@{}}3/3\\{\scriptsize ${<}10^{-4},\ {<}10^{-4},\ {<}10^{-4}$}\end{tabular} & \begin{tabular}[t]{@{}c@{}}0/3\\{\scriptsize $1.00,\ 0.39,\ 0.24$}\end{tabular} & \begin{tabular}[t]{@{}c@{}}3/3\\{\scriptsize ${<}10^{-4},\ {<}10^{-4},\ {<}10^{-4}$}\end{tabular}\\[2pt]
NodeSnap-Lite & elements scored independently & \begin{tabular}[t]{@{}c@{}}3/3\\{\scriptsize $0.03,\ 0.02,\ 0.02$}\end{tabular} & \begin{tabular}[t]{@{}c@{}}0/3\\{\scriptsize $0.68,\ 0.68,\ 0.27$}\end{tabular} & \begin{tabular}[t]{@{}c@{}}3/3\\{\scriptsize ${<}10^{-4},\ {<}10^{-4},\ {<}10^{-4}$}\end{tabular}\\[2pt]
NodeSnap-Lite & shuffled-text control & \begin{tabular}[t]{@{}c@{}}3/3\\{\scriptsize ${<}10^{-4},\ {<}10^{-4},\ {<}10^{-4}$}\end{tabular} & \begin{tabular}[t]{@{}c@{}}3/3\\{\scriptsize $0.01,\ {<}10^{-3},\ 0.004$}\end{tabular} & \begin{tabular}[t]{@{}c@{}}3/3\\{\scriptsize ${<}10^{-4},\ {<}10^{-4},\ {<}10^{-4}$}\end{tabular}\\[2pt]
NodeSnap-Lite & displaced-box control & \begin{tabular}[t]{@{}c@{}}3/3\\{\scriptsize ${<}10^{-4},\ {<}10^{-4},\ 0.004$}\end{tabular} & \begin{tabular}[t]{@{}c@{}}2/3\\{\scriptsize $0.01,\ 0.93,\ 0.004$}\end{tabular} & \begin{tabular}[t]{@{}c@{}}3/3\\{\scriptsize ${<}10^{-4},\ {<}10^{-4},\ {<}10^{-4}$}\end{tabular}\\[2pt]
Displaced-box control & without pixels & \begin{tabular}[t]{@{}c@{}}0/3\\{\scriptsize $0.93,\ 0.61,\ 0.85$}\end{tabular} & \begin{tabular}[t]{@{}c@{}}0/3\\{\scriptsize $0.56,\ 0.32,\ 0.14$}\end{tabular} & \begin{tabular}[t]{@{}c@{}}0/3\\{\scriptsize $0.87,\ 0.51,\ 1.00$}\end{tabular}\\[2pt]
Without DOM text & shuffled-text control & \begin{tabular}[t]{@{}c@{}}3/3\\{\scriptsize ${<}10^{-4},\ {<}10^{-4},\ 0.002$}\end{tabular} & \begin{tabular}[t]{@{}c@{}}2/3\\{\scriptsize $0.004,\ 0.004,\ 0.0504$}\end{tabular} & \begin{tabular}[t]{@{}c@{}}3/3\\{\scriptsize ${<}10^{-4},\ {<}10^{-4},\ {<}10^{-4}$}\end{tabular}\\[2pt]
Without pixels & without DOM text & \begin{tabular}[t]{@{}c@{}}1/3\\{\scriptsize $0.75,\ 0.11,\ 0.03$}\end{tabular} & \begin{tabular}[t]{@{}c@{}}1/3\\{\scriptsize $0.01,\ 0.93,\ 0.80$}\end{tabular} & \begin{tabular}[t]{@{}c@{}}0/3\\{\scriptsize $0.30,\ 0.82,\ 0.57$}\end{tabular}\\[2pt]
\bottomrule
\end{tabular}
}
\caption{Paired tests on Holo1.5-3B (McNemar's exact test, two-sided). Each cell gives the number of seeds on which
the two conditions differ at $p<0.05$, out of the seeds run, and beneath it the $p$-value of each seed. \emph{Same
configuration}: \nsl{} trained for 12 epochs with hidden width 1024, as \ns.}\label{tab:pairs}\end{table}

\begin{table}[ht]\centering\footnotesize
\resizebox{\linewidth}{!}{\begin{tabular}{llccc}\toprule
Condition & Compared with & Cross-Task & Cross-Website & Cross-Domain\\\midrule
NodeSnap & pointing & \begin{tabular}[t]{@{}c@{}}3/3\\{\scriptsize ${<}10^{-4},\ {<}10^{-4},\ {<}10^{-4}$}\end{tabular} & \begin{tabular}[t]{@{}c@{}}0/3\\{\scriptsize $0.18,\ 0.46,\ 0.08$}\end{tabular} & \begin{tabular}[t]{@{}c@{}}3/3\\{\scriptsize ${<}10^{-4},\ {<}10^{-3},\ {<}10^{-4}$}\end{tabular}\\[2pt]
NodeSnap-Lite & pointing & \begin{tabular}[t]{@{}c@{}}0/2\\{\scriptsize $0.45,\ 0.49$}\end{tabular} & \begin{tabular}[t]{@{}c@{}}2/2\\{\scriptsize $0.03,\ 0.02$}\end{tabular} & \begin{tabular}[t]{@{}c@{}}2/2\\{\scriptsize ${<}10^{-4},\ {<}10^{-4}$}\end{tabular}\\[2pt]
NodeSnap-Lite & without pixels & \begin{tabular}[t]{@{}c@{}}2/2\\{\scriptsize $0.003,\ {<}10^{-4}$}\end{tabular} & \begin{tabular}[t]{@{}c@{}}2/2\\{\scriptsize $0.002,\ {<}10^{-3}$}\end{tabular} & \begin{tabular}[t]{@{}c@{}}2/2\\{\scriptsize ${<}10^{-4},\ {<}10^{-4}$}\end{tabular}\\[2pt]
NodeSnap-Lite & without DOM text & \begin{tabular}[t]{@{}c@{}}2/2\\{\scriptsize ${<}10^{-4},\ {<}10^{-4}$}\end{tabular} & \begin{tabular}[t]{@{}c@{}}2/2\\{\scriptsize $0.0498,\ 0.007$}\end{tabular} & \begin{tabular}[t]{@{}c@{}}2/2\\{\scriptsize ${<}10^{-4},\ {<}10^{-4}$}\end{tabular}\\[2pt]
NodeSnap-Lite & displaced-box control & \begin{tabular}[t]{@{}c@{}}2/2\\{\scriptsize $0.006,\ {<}10^{-4}$}\end{tabular} & \begin{tabular}[t]{@{}c@{}}2/2\\{\scriptsize $0.002,\ 0.045$}\end{tabular} & \begin{tabular}[t]{@{}c@{}}2/2\\{\scriptsize ${<}10^{-4},\ {<}10^{-4}$}\end{tabular}\\[2pt]
Displaced-box control & without pixels & \begin{tabular}[t]{@{}c@{}}0/2\\{\scriptsize $1.00,\ 0.73$}\end{tabular} & \begin{tabular}[t]{@{}c@{}}0/2\\{\scriptsize $1.00,\ 0.20$}\end{tabular} & \begin{tabular}[t]{@{}c@{}}0/2\\{\scriptsize $0.64,\ 0.27$}\end{tabular}\\[2pt]
Without pixels & without DOM text & \begin{tabular}[t]{@{}c@{}}2/2\\{\scriptsize ${<}10^{-4},\ 0.02$}\end{tabular} & \begin{tabular}[t]{@{}c@{}}0/2\\{\scriptsize $0.51,\ 0.81$}\end{tabular} & \begin{tabular}[t]{@{}c@{}}2/2\\{\scriptsize ${<}10^{-4},\ 0.03$}\end{tabular}\\[2pt]
\bottomrule
\end{tabular}
}
\caption{Paired tests on Qwen2.5-VL-3B, in the format of Table~\ref{tab:pairs}.}\label{tab:pairsqwen}
\end{table}

\begin{table}[ht]\centering\small
\begin{tabular}{llccc}\toprule
Backbone & Condition & Cross-Task & Cross-Website & Cross-Domain\\\midrule
Holo1.5-3B & NodeSnap-Lite & 31.9 / 33.0 / 30.7 & 22.4 / 22.4 / 23.0 & 27.9 / 28.7 / 27.2\\
 & \textbf{NodeSnap} & 39.9 / 40.9 / 38.8 & 29.6 / 31.9 / 31.7 & 35.8 / 36.1 / 37.2\\
\addlinespace
Qwen2.5-VL-3B & NodeSnap-Lite & 32.2 / 32.1 & 25.3 / 25.2 & 28.8 / 28.1\\
 & \textbf{NodeSnap} & 40.7 / 39.1 / 37.7 & 32.5 / 31.6 / 33.2 & 39.2 / 36.6 / 37.1\\
\bottomrule
\end{tabular}

\caption{Element accuracy (\%) of each seed of the two selectors, in the order of the seeds. The standard deviation
over the seeds is at most 1.5 points.}\label{tab:seeds}\end{table}
\begin{table}[ht]\centering\small
\begin{tabular}{llccc}\toprule
Backbone & Condition & Cross-Task & Cross-Website & Cross-Domain\\\midrule
Holo1.5-3B & NodeSnap-Lite & $+$6.2 [$+$1.9, $+$10.3] & $-$1.6 [$-$7.4, $+$3.3] & $-$0.4 [$-$2.9, $+$2.3]\\
 & \textbf{NodeSnap} & $+$14.2 [$+$10.5, $+$18.0] & $+$6.8 [$+$0.2, $+$12.3] & $+$8.0 [$+$5.7, $+$10.4]\\
\addlinespace
Qwen2.5-VL-3B & NodeSnap-Lite & $+$1.6 [$-$3.0, $+$6.4] & $-$5.0 [$-$12.0, $+$0.7] & $-$4.8 [$-$8.3, $-$1.3]\\
 & \textbf{NodeSnap} & $+$8.6 [$+$4.9, $+$12.7] & $+$2.2 [$-$4.9, $+$7.9] & $+$4.4 [$+$2.1, $+$6.8]\\
\bottomrule
\end{tabular}

\caption{Difference in element accuracy from pointing (points), with the 95\% interval of a bootstrap that resamples
whole websites (64, 10, and 53 websites on the three splits). Differences are means over the seeds, as in
Table~\ref{tab:result}. For \ns{} the interval excludes zero in the five cases in which McNemar's test is significant
on every seed.}\label{tab:cluster}\end{table}

\section{Relaxed Matching}\label{app:relaxed}
Mind2Web may annotate an element above or below the one that a method selects in the DOM tree
(Section~\ref{sec:related}). Table~\ref{tab:relaxed} applies two relaxations of the annotation to every condition. The
first also accepts a selection that lies inside the box of a target. A click on such an element reaches the target, and
the rule is a geometric counterpart of the relaxation of \citet{shen2024scribeagent}, who accept the children and
grandchildren of the target. The second also accepts a selection that encloses the box of a target, which is the most
favourable reading of an index answer that names another container of the target. A click on such an element reaches the
target only if it happens to fall on it. Under both relaxations the candidate formats remain significantly below
pointing. Under the first, \ns{} is significantly more accurate than pointing on both backbones. Under the second it is
so on Holo1.5-3B, and on one of three seeds on Qwen2.5-VL-3B, because this rule credits pointing for locations that fall
outside the target but inside one of its other containers.

\begin{table}[ht]\centering\small
\begin{tabular}{lcccccc}\toprule
& \multicolumn{3}{c}{Holo1.5-3B} & \multicolumn{3}{c}{Qwen2.5-VL-3B}\\
\cmidrule(lr){2-4}\cmidrule(lr){5-7}
Condition & strict & contents & full & strict & contents & full\\\midrule
Set-of-mark & 8.6 & 9.1 & 20.8 & 8.2 & 9.0 & 24.2\\
Textual list & 9.1 & 9.6 & 27.2 & 11.1 & 11.4 & 30.6\\
Pointing & 28.3 & 29.6 & 32.7 & 33.3 & 34.6 & 38.2\\
\midrule
NodeSnap-Lite & 27.9 & 28.5 & 29.2 & 28.5 & 29.0 & 29.7\\
\textbf{NodeSnap} & \textbf{36.4} & \textbf{36.8} & \textbf{37.8} & \textbf{37.7} & \textbf{38.3} & \textbf{39.2}\\
\bottomrule
\end{tabular}

\caption{Element accuracy (\%) on Cross-Domain ($n=2\,879$) under three matching rules. Strict: the selection is a
target. Contents: the selection is a target or lies wholly inside the box of a target. Full: the selection is a
target, lies inside one, or wholly encloses one. Means over the seeds for \nsl{} and \ns. Both candidate formats remain below
pointing under every rule. \ns{} remains above it, although under the full rule its margin on Qwen2.5-VL-3B is about one
point and significant on one seed of three.}\label{tab:relaxed}\end{table}

\section{Region Accuracy and Node Precision on the Test Splits}\label{app:regionnode}
Table~\ref{tab:regionnode} lists the region accuracy and node precision plotted in Figure~\ref{fig:decomposition}(a)
and summarized in Section~\ref{sec:regionnode}. The product of the two measures is the element accuracy of
Table~\ref{tab:result}, up to rounding.

\begin{table}[ht]\centering\small
\begin{tabular}{llcccccc}\toprule
& & \multicolumn{2}{c}{Cross-Task} & \multicolumn{2}{c}{Cross-Website} & \multicolumn{2}{c}{Cross-Domain}\\
\cmidrule(lr){3-4}\cmidrule(lr){5-6}\cmidrule(lr){7-8}
Backbone & Condition & region & node & region & node & region & node\\\midrule
Holo1.5-3B & Pointing & 30.2 & 85.0 & 26.8 & 90.3 & 33.6 & 84.5\\
 & NodeSnap-Lite & 33.7 & 94.5 & 24.6 & 91.8 & 29.3 & 95.3\\
 & \textbf{NodeSnap} & \textbf{41.7} & \textbf{95.5} & \textbf{33.4} & \textbf{92.9} & \textbf{38.2} & \textbf{95.1}\\
\addlinespace
Qwen2.5-VL-3B & Pointing & 36.0 & 84.8 & 36.0 & 83.9 & 39.3 & 84.7\\
 & NodeSnap-Lite & 33.6 & 95.7 & 27.6 & 91.4 & 29.7 & 96.0\\
 & \textbf{NodeSnap} & \textbf{41.5} & \textbf{94.4} & \textbf{35.1} & \textbf{92.3} & \textbf{39.5} & \textbf{95.3}\\
\bottomrule
\end{tabular}

\caption{Region accuracy and node precision (\%) of pointing and of the two selectors on the three test splits
($n=860$, 656, and 2\,879 screens). region: region accuracy; node: node precision. Means over three seeds, two for \nsl{}
on Qwen2.5-VL-3B. Pointing is deterministic and evaluated once. \ns{} (bold) is the proposed method.}\label{tab:regionnode}
\end{table}

\end{document}